\documentclass[10pt,twocolumn,letterpaper]{article}

\usepackage[pagenumbers]{cvpr}       

\ifdefined\XeTeXinterchartoks
  \PassOptionsToPackage{no-math}{fontspec}
  \usepackage{xeCJK}
\fi

\usepackage{tikz}
\usepackage{placeins}
\usepackage{cuted}
\usepackage{colortbl}
\usepackage{longtable}
\usepackage{pifont}
\DeclareRobustCommand{\cmark}{\textcolor{green!50!black}{\ding{51}}}
\DeclareRobustCommand{\xmark}{\textcolor{red!75!black}{\ding{55}}}
\usetikzlibrary{arrows.meta,positioning,calc}

\usepackage[protrusion=true,expansion=false]{microtype}
\DeclareMicrotypeSet[protrusion]{arlifttext}{encoding=OT1,family=ptm}
\UseMicrotypeSet[protrusion]{arlifttext}

\ifdefined\nolinenumbers\else
  \newenvironment{nolinenumbers}{}{}
\fi

\usepackage{stfloats}
\definecolor{cvprblue}{rgb}{0.21,0.49,0.74}
\usepackage[pagebackref,breaklinks,colorlinks,allcolors=cvprblue]{hyperref}

\def\confName{CVPR}
\def\confYear{2027}

\title{ARLIFT: Training-Free Resolution Extrapolation\\
for Few-Step Autoregressive Video Generation}

\definecolor{headerurl}{RGB}{208,25,66}
\newcommand{\PublicAuthorNames}{Gezhi Zhu$^{1}$ \qquad Xuemei Zhou$^{2}$ \qquad Teng Long$^{3}$ \qquad Vincent Tao Hu$^{1}$}
\newcommand{\PublicAffiliations}{{\normalsize $^{1}$~School of Software Engineering, Huazhong University of Science and Technology}\\[0.1em]
{\normalsize $^{2}$~Centrum voor Wiskunde en Informatica (CWI)} \qquad {\normalsize $^{3}$~University of Trento}}
\newcommand{\PublicProjectLink}{\\[0.55em]{\small Project Page: {\hypersetup{urlcolor=headerurl}\url{https://vibe-hust.github.io/arlift_page/}}}\\[-0.05em]
{\small Code: {\hypersetup{urlcolor=headerurl}\url{https://github.com/vibe-hust/arlift_code}}}}
\newcommand{\PublicAuthorBlock}{\PublicAuthorNames\\[0.45em]\PublicAffiliations\PublicProjectLink}
\makeatletter
\newcommand{\PublicEmailFootnote}{%
  \begingroup
  \renewcommand{\@makefntext}[1]{\noindent##1}%
  \footnotetext{Emails: Gezhi Zhu (\href{mailto:tetude@hust.edu.cn}{\texttt{tetude@hust.edu.cn}}), Vincent Tao Hu (\href{mailto:taohu620@gmail.com}{\texttt{taohu620@gmail.com}}).}%
  \endgroup
}
\makeatother
\author{\PublicAuthorBlock}
\hypersetup{pdfauthor={Gezhi Zhu, Xuemei Zhou, Teng Long, Vincent Tao Hu},pdfsubject={Research preprint}}

\hypersetup{pdftitle={ARLIFT: Training-Free Resolution Extrapolation for Few-Step Autoregressive Video Generation}}
\input{reference-names}
\makeatletter
\newwrite\MainPaperContentsStream
\newif\ifMainPaperContentsExport
\newcommand{\StartMainPaperContentsExport}{%
  \immediate\openout\MainPaperContentsStream=main-paper-contents.toc\relax
  \MainPaperContentsExporttrue
  \let\MainPaperOriginalAddContentsLine\addcontentsline
  \renewcommand{\addcontentsline}[3]{%
    \MainPaperOriginalAddContentsLine{##1}{##2}{##3}%
    \ifMainPaperContentsExport
      \def\MainPaperExtension{##1}\def\MainPaperTOC{toc}%
      \ifx\MainPaperExtension\MainPaperTOC
        \ifcsname MainPaperExportLevel@##2\endcsname
          \protected@write\MainPaperContentsStream{}{%
            \string\MainPaperContentsEntry{##2}{##3}{\thepage}}%
        \fi
      \fi
    \fi}}
\newcommand{\StopMainPaperContentsExport}{\MainPaperContentsExportfalse}
\@namedef{MainPaperExportLevel@section}{}
\@namedef{MainPaperExportLevel@subsection}{}
\@namedef{MainPaperExportLevel@subsubsection}{}
\@namedef{MainPaperExportLevel@paragraph}{}
\newcommand{\MainPaperContentsEntry}[3]{\csname l@#1\endcsname{#2}{#3}}

\makeatother

\makeatletter
\newcommand{\CompactAppendixOutline}{%
  \patchcmd{\l@section}{1.0em \@plus\p@}{0.35em \@plus\p@}{}{}}
\makeatother
\begin{document}
\StartMainPaperContentsExport
\hypersetup{hypertexnames=false}
\addtocontents{toc}{\protect\noindent\protect\textbf{Main Paper}\protect\par\protect\nopagebreak\protect\smallskip}

\newcommand{\paperteaser}{%
\begin{center}
  \begin{minipage}{\linewidth}
  \centering
  \includegraphics[width=0.87\linewidth]{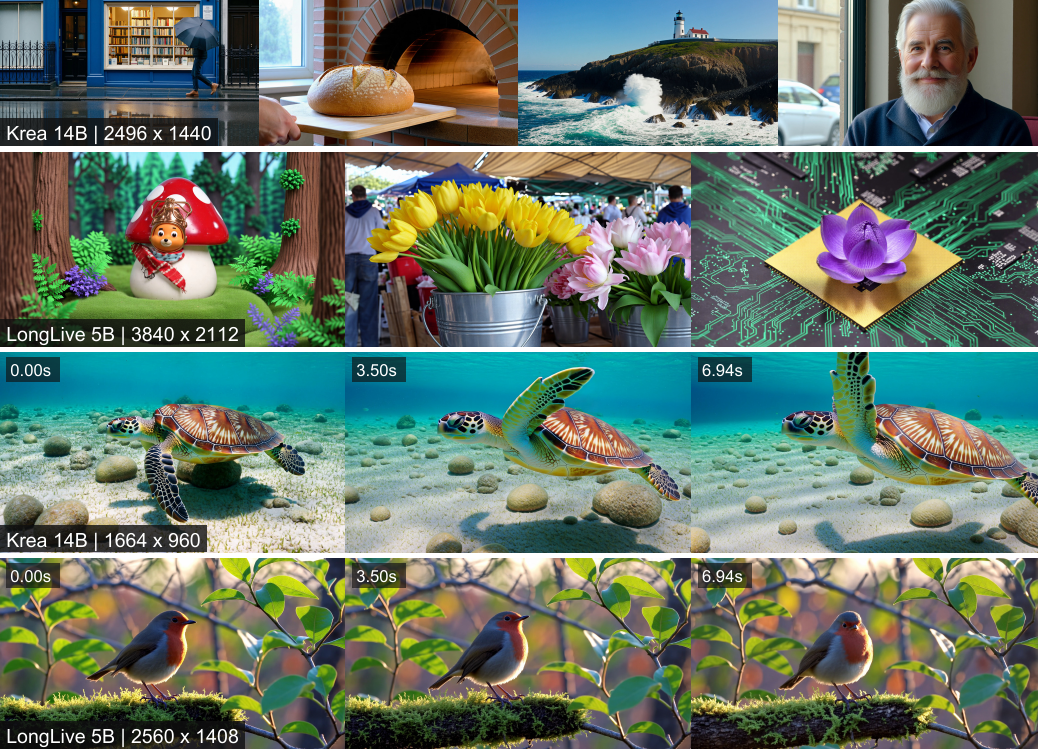}
  \captionsetup{hypcap=false}
  \captionof{figure}{\textbf{High-resolution video generation with Krea 14B and LongLive 5B.} The top two rows show opening frames from different videos generated at $3\times$ spatial expansion, reaching $2496\times1440$ with Krea and $3840\times2112$ with LongLive. The bottom two rows show frames sampled at 0.00, 3.50, and 6.94s from two videos generated at $2\times$ spatial expansion. }
  \label{fig:teaser}
  \captionsetup{hypcap=true}
  \end{minipage}
\end{center}
}

\newcommand{\papermethodoverview}{%
\begin{figure*}[!t]
  \centering
  \includegraphics[width=\linewidth]{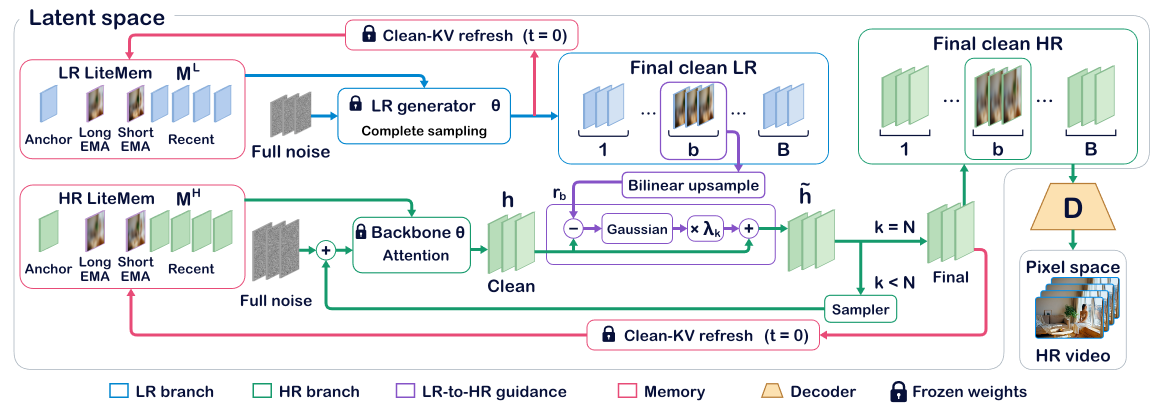}
  \caption{\textbf{Overview of ARLIFT.} The LR branch produces a fixed latent reference for Gaussian-filtered guidance of HR denoising. The HR branch synthesizes finer appearance under this reference, and each branch independently maintains its temporal context.}
  \label{fig:method_overview}
\end{figure*}
}


\twocolumn[{%
\begin{@twocolumnfalse}
\begin{nolinenumbers}
\maketitle
\paperteaser
\end{nolinenumbers}
\end{@twocolumnfalse}
}]
\PublicEmailFootnote
\begin{abstract}
Extending few-step autoregressive video models beyond their native resolution is challenging: denoising offers few opportunities to correct structural errors before they propagate through the generation history. We present ARLIFT, a training-free framework that couples low- and high-resolution generation using the same frozen backbone. The low-resolution branch first completes the video; its final block latents are spatially upsampled into fixed references for corresponding high-resolution blocks. Gaussian-filtered reference residuals guide coarse structure while preserving the high-resolution prediction's contribution to fine detail. Guidance decays across prediction stages and is disabled in the final stages. We adopt compact MemRoPE histories independently in both branches to support temporal continuity. On Krea Realtime 14B and LongLive 2.0 5B, ARLIFT doubles the native width and height and improves VBench imaging quality over interpolation and the compared resolution-extrapolation baselines. Temporal results vary by backbone; LongLive ablations show improved subject consistency, background consistency, and motion smoothness with compact history.
\end{abstract}
    
\section{Introduction}
\label{sec:intro}

Diffusion models support high-quality image generation~\cite{ho2020ddpm} and video generation~\cite{ho2022video,blattmann2023videoldm}. Increasing spatial resolution expands the token sequence and attention cost in transformer-based backbones~\cite{vaswani2017attention,peebles2023dit}. We aim to enable generation beyond a model's native resolution without retraining. Few-step autoregressive models offer an efficient basis for this goal: they use previously generated content as context and extend the video block by block~\cite{yin2025causvid,huang2025selfforcing}. Few-step generation leaves a limited denoising budget for correcting each block. Errors that remain can then propagate through the generation history~\cite{huang2025selfforcing,zhang2025framepack}.

CineScale~\cite{chen2026cinescale} and FreeSwim~\cite{wu2025freeswim} have demonstrated effective high-resolution generation in their original multi-step pipelines with bidirectional attention. When transferred to few-step autoregressive backbones, however, the available refinement budget and temporal context both change. In our adaptations, the generated videos can lack clarity or preserve fine detail poorly. This motivates a design that lets a high-resolution (HR) branch generate fine detail under a low-resolution (LR) structural reference.

We introduce ARLIFT for training-free resolution extrapolation with frozen few-step autoregressive backbones. Both branches use the same model weights and text conditioning. The LR branch first completes the video, and the HR branch uses the corresponding final LR block latents as fixed references. At each guided prediction stage, we correct the HR estimate with a Gaussian-filtered reference residual, emphasizing coarse structure while retaining the HR model's contribution to fine detail. The reference stays fixed, but the residual is recomputed as the HR prediction evolves. Guidance decays across stages and is disabled in the final stages.

Each branch also maintains its own temporal history to support continuity of the LR reference and HR appearance across blocks. We use LiteMem, a compact configuration of MemRoPE's bounded-history mechanism~\cite{kim2026memrope}, with independent long- and short-term summaries in each branch (Section~\ref{sec:long_video_method}).

We implement the framework on Krea Realtime 14B~\cite{krea_realtime} and LongLive 2.0 5B~\cite{longlive2}, referred to as Krea and LongLive below, while retaining their respective block sizes and sampling procedures. Figure~\ref{fig:teaser} shows representative outputs. Our contributions are summarized as follows:
\begin{itemize}
  \item \textbf{Guidance for training-free resolution extrapolation.} We introduce ARLIFT, which guides frozen few-step autoregressive video models using fixed references from completed LR blocks. Repeated, decaying Gaussian-filtered corrections constrain coarse structure while retaining the HR model's contribution to fine detail.
  \item \textbf{Independent temporal context across resolutions.} We combine spatial guidance with separate, bounded histories for the LR and HR branches. Using a compact MemRoPE configuration~\cite{kim2026memrope}, each branch maintains its own temporal context to support continuity of the structural references and generated HR appearance.
  \item \textbf{Validation across video-generation backbones.} ARLIFT doubles the output width and height on Krea Realtime 14B and LongLive 2.0 5B, improving imaging quality over interpolation and adapted resolution-extrapolation baselines. LongLive ablations demonstrate temporal benefits from compact history, while a MiniMax-H3 extension achieves a five-metric mean comparable to trained IC refinement~\cite{gao2026openh3regenerate2k}.
\end{itemize}

\begin{table}[t]
  \centering
  \caption{\textbf{Comparison of generation mechanisms.} Resolution: spatial resolution extrapolation; Guidance: iterative low-frequency reference correction; AR: few-step autoregressive generation; Memory: bounded temporal history across video blocks. }
  \label{tab:related_mechanisms}
  \small
  \setlength{\tabcolsep}{2pt}
  \renewcommand{\arraystretch}{1.15}
  \begin{tabular*}{\columnwidth}{@{\extracolsep{\fill}}lcccc@{}}
    \toprule
    \textbf{Method} & \textbf{Resolution} & \textbf{Guidance} & \textbf{AR} & \textbf{Memory} \\
    \midrule
    CineScale~\cite{chen2026cinescale} & \cmark{} & \xmark{} & \xmark{} & \xmark{} \\
    FreeSwim~\cite{wu2025freeswim} & \cmark{} & \xmark{} & \xmark{} & \xmark{} \\
    MemRoPE~\cite{kim2026memrope} & \xmark{} & \xmark{} & \cmark{} & \cmark{} \\
    \midrule
    \textbf{ARLIFT (Ours)} & \cmark{} & \cmark{} & \cmark{} & \cmark{} \\
    \bottomrule
  \end{tabular*}
\end{table}

\section{Related work}
\label{sec:related}
\papermethodoverview

\paragraph{Training-free resolution extrapolation.}
Training-free resolution extrapolation aims to generate videos beyond a model's native spatial resolution without updating its weights~\cite{chen2026cinescale,wu2025freeswim} (Table~\ref{tab:related_mechanisms}). Related image methods explore training-free resolution extrapolation~\cite{bar2023multidiffusion,he2024scalecrafter,du2024demofusion,huang2024fouriscale} in latent diffusion models~\cite{rombach2022ldm}, as well as low-frequency reference conditioning~\cite{choi2021ilvr}. CineScale~\cite{chen2026cinescale} addresses structural repetition and visual fragmentation when models generate beyond their training resolution. It adjusts rotary positional encoding and combines noise addition with denoising refinement after upsampling LR latents. FreeSwim~\cite{wu2025freeswim} uses sliding-window attention to maintain a receptive field close to the training scale, while another branch with a global receptive field provides guidance to balance local detail and overall consistency. When these methods are transferred to a few-step autoregressive backbone, each video block has limited opportunities for refinement, and previously generated content also influences subsequent blocks.

\paragraph{Autoregressive video generation.}
Autoregressive video generation produces frames or temporal blocks in chronological order, using previously generated content to condition subsequent generation~\cite{chen2024diffusionforcing,yu2025videomar}. Fast diffusion sampling is supported by accelerated solvers~\cite{song2021ddim,zhao2023unipc} and distillation~\cite{salimans2022progressive,song2023consistency}. Krea~\cite{krea_realtime} and LongLive~\cite{longlive2} combine few-step sampling with autoregressive generation, providing a basis for efficient continuous video synthesis. Historical context helps connect adjacent video blocks, but it may also propagate existing generation errors into later content~\cite{huang2025selfforcing}.

\paragraph{Memory for long videos.}
As video generation progresses, the way historical information is retained affects the coherence of subsequent content~\cite{yang2026longlive,zhang2025framepack}. Retaining only recent context may lose earlier scene and subject information, whereas storing the entire history leads to a continuously growing cache~\cite{kim2026memrope}. MemRoPE~\cite{kim2026memrope} updates long- and short-term summaries through exponential moving averages (EMAs), compresses historical information into a fixed-size cache, and applies rotary positional encoding (RoPE)~\cite{su2024roformer} when reading the cached keys. This separates historical aggregation from positional encoding. Our LiteMem configuration follows this summary mechanism and reduces the historical context from nine to seven latent-frame key/value (K/V) slots, excluding the current generation block. We maintain it independently in the LR and HR branches to support continuity of both the structural reference and the HR branch's generated appearance.

\section{Method}
\label{sec:method}

As shown in Figure~\ref{fig:method_overview}, ARLIFT first completes LR video generation, then uses its final latents as fixed structural references for the HR branch. Cross-resolution guidance constrains the current HR block, while each branch's own temporal context supports continuation of previously generated content.

\subsection{Cross-resolution autoregressive synthesis}
\label{sec:dual_branch}
We implement ARLIFT on Krea~\cite{krea_realtime} and LongLive~\cite{longlive2}. The LR and HR branches share the same frozen model weights and text conditioning, but maintain separate initial noise, sampling states, and historical contexts.

The two branches share a temporal partition: corresponding blocks cover the same video interval on different spatial token grids. Each branch predicts a block using the text prompt and its own completed history.

The LR branch first completes the entire video and saves the final clean latents for all frames in each temporal block. The HR branch then starts from independent noise and generates blocks in chronological order. For HR block $b$, we construct a reference from the final latents of the corresponding LR block $b$ and combine it with the HR branch's own completed history for prediction. There is no feedback from HR generation to the completed LR sequence.

Only the final clean LR prediction is transferred across resolutions. Intermediate LR predictions and LR K/V caches are excluded from HR denoising. Both backbones use final LR predictions as references despite their different sampling trajectories. The reference supplies the spatial layout, while the HR branch generates the output on its larger latent grid.

\subsection{Block-final low-frequency guidance}
\label{sec:latent_guidance}

Let $b$ denote a temporal block, and let $k\in\{1,\ldots,N\}$ index the $N$ clean-latent predictions within that block, excluding separate cache-refresh passes. We denote the clean-latent estimates from the LR and HR branches at stage $k$ by $\hat{\mathbf{z}}^L_{0,b,k}$ and $\hat{\mathbf{z}}^H_{0,b,k}$, respectively, where the subscript $0$ indicates the predicted clean target. For each HR block, we spatially upsample the corresponding LR block's final prediction to construct a fixed reference:
\begin{equation}
  \mathbf{r}_b=\operatorname{Up}_{\mathrm{lat}}\!\left(\hat{\mathbf{z}}^L_{0,b,N}\right).
  \label{eq:latent_reference}
\end{equation}

Here, $\operatorname{Up}_{\mathrm{lat}}$ denotes bilinear upsampling in latent space. It increases only the spatial dimensions, leaving the temporal dimension unchanged. The operation acts directly on the latents, bypassing image decoding and re-encoding, and does not re-noise the reference. The reference $\mathbf{r}_b$ contains the final states of all frames in the corresponding LR block and remains constant throughout that HR block's denoising.

At the $k$-th prediction of the HR branch, we compute the residual between the fixed reference and the current clean-latent estimate. We apply spatial Gaussian filtering to this residual and add the result to the HR prediction with a stage-dependent weight:
\begin{equation}
  \widetilde{\mathbf{z}}^H_{0,b,k}
  =\hat{\mathbf{z}}^H_{0,b,k}
  +\lambda_k\boldsymbol{\mathcal{G}}_{\sigma_G}\!\left(\mathbf{r}_b-\hat{\mathbf{z}}^H_{0,b,k}\right).
  \label{eq:latent_fusion}
\end{equation}

The operator $\boldsymbol{\mathcal{G}}_{\sigma_G}$ performs spatial Gaussian filtering independently on each frame and channel, and $\lambda_k$ controls the guidance strength at stage $k$.

\paragraph{Preserving the HR prediction.}
The filter acts on the reference residual, not on the entire HR output. To see the distinction, let $\mathbf{h}=\hat{\mathbf{z}}^H_{0,b,k}$ and $\mathbf{I}$ be the identity operator. By linearity, Equation~\eqref{eq:latent_fusion} can be written as
\begin{equation*}
  \begin{aligned}
    \widetilde{\mathbf{z}}^H_{0,b,k}
    ={}&(\mathbf{I}-\boldsymbol{\mathcal{G}}_{\sigma_G})\mathbf{h}\\
       &+(1-\lambda_k)\boldsymbol{\mathcal{G}}_{\sigma_G}\mathbf{h}
        +\lambda_k\boldsymbol{\mathcal{G}}_{\sigma_G}\mathbf{r}_b.
  \end{aligned}
\end{equation*}
For $0\leq\lambda_k\leq1$, the latter two terms blend the filtered HR estimate and LR reference, while the component complementary to the Gaussian low-pass remains from the HR prediction. When $\lambda_k=1$, this reduces to $(\mathbf{I}-\boldsymbol{\mathcal{G}}_{\sigma_G})\mathbf{h}+\boldsymbol{\mathcal{G}}_{\sigma_G}\mathbf{r}_b$; when $\lambda_k=0$, the original HR prediction is retained. Gaussian filtering attenuates frequencies continuously, so this is not a strict separation at a frequency cutoff. The operation supplies a structural correction while retaining the HR model's own contribution to fine appearance. It does not average across video frames; temporal context is maintained separately as described in Section~\ref{sec:long_video_method}.

Gaussian filtering also weakens some intermediate-scale corrections, and the HR estimate changes during denoising. We therefore recompute the residual from the fixed reference $\mathbf{r}_b$ at each guided stage to keep the HR estimate aligned with LR structure. Each correction changes the next sampling state and clean estimate, producing a new residual. The same fixed weight sequence is used for every block: guidance is strongest initially, decays across stages, and is disabled in the final stages to allow further HR detail synthesis. Corrections use the backbone's existing prediction stages, adding neither denoising iterations nor learned parameters. Section~\ref{sec:exp_setup} reports the Gaussian-kernel parameters and stage weights; Appendix~\ref{sec:supp_implementation} gives their construction.

The corrected clean prediction enters the backbone's native sampler to form the next state. After each block, the branch refreshes its temporal context from the final clean latent. This history update neither replaces the LR reference nor adds a guided sampling stage. In the HR branch, it carries the appearance generated under LR guidance forward, connecting correction within a block to continuation across blocks. Backbone-specific procedures are given in Section~\ref{sec:exp_setup} and Appendix~\ref{sec:supp_implementation}.

\subsection{Independent temporal context}
\label{sec:long_video_method}
Cross-resolution guidance constrains the current HR block, while temporal context supports continuity between blocks. We maintain independent histories to support the LR branch as a consistent reference source and the HR branch in retaining its generated appearance.

LiteMem follows MemRoPE~\cite{kim2026memrope}, reducing the adopted configuration's three fixed anchors to one. Once initialized, branch $q\in\{L,H\}$ maintains the following history after block $b$:
\begin{equation}
  \begin{aligned}
    \boldsymbol{\mathcal{H}}_b^q=\big[&\mathbf{A}^q,\mathbf{M}_b^{q,\ell},\mathbf{M}_b^{q,s},\\
                      &\mathbf{R}_{b,1}^q,\mathbf{R}_{b,2}^q,\mathbf{R}_{b,3}^q,\mathbf{R}_{b,4}^q\big].
  \end{aligned}
  \label{eq:branch_history}
\end{equation}
Figure~\ref{fig:method_overview} denotes these complete histories by $\mathbf{M}^{L}$ and $\mathbf{M}^{H}$, respectively. The seven historical latent-frame K/V slots comprise a first-frame anchor $\mathbf{A}^q$, long- and short-term summaries $\mathbf{M}_b^{q,\ell}$ and $\mathbf{M}_b^{q,s}$, and four recent frames $\mathbf{R}_{b,i}^q$, excluding the next block to be generated. The summaries follow
\begin{equation}
  \mathbf{M}_b^{q,u}=(1-\alpha_u)\mathbf{M}_{b-1}^{q,u}+\alpha_u\overline{\mathbf{E}}_b^q,
  \quad u\in\{\ell,s\},
  \label{eq:branch_memory_update}
\end{equation}
where $\overline{\mathbf{E}}_b^q$ pools evicted history over temporal and spatial dimensions and broadcasts it to a summary slot. We update keys and values separately; $\alpha_u$ weights new information. Rates are given in Section~\ref{sec:exp_setup}, and initialization and cache refresh in Appendix~\ref{sec:supp_implementation}.

\begingroup
\setlength{\intextsep}{9pt plus 2pt minus 2pt}
\section{Experiments}
\label{sec:experiments}

\subsection{Experimental setup}
\label{sec:exp_setup}
We evaluate the full autoregressive framework on Krea~\cite{krea_realtime} and LongLive~\cite{longlive2}, keeping both backbones frozen. We double the native width and height, producing videos of $1664\times960$ and $2560\times1408$, respectively, using the same 24 text prompts per backbone. Comparisons include bicubic interpolation of LR outputs (LR + interpolation), CineScale~\cite{chen2026cinescale}, and FreeSwim~\cite{wu2025freeswim}. FreeSwim retains its spatial attention and feature-caching mechanisms within causal blocks; Appendix~\ref{sec:supp_freeswim} details this adaptation.

\paragraph{Generation settings.}
Both backbones use a $13\times13$ spatial Gaussian kernel with $\sigma_G=1$ HR latent pixel and reflection padding. For $N=5$ prediction stages per block, the fixed weights are $\boldsymbol{\lambda}=(1,\tfrac13,\tfrac19,0,0)$. Each branch has seven historical K/V slots, with long- and short-term summary update weights of $0.01$ and $0.1$. Krea uses three latent frames per block and its native re-noising sampler; LongLive uses eight latent frames, four UniPC~\cite{zhao2023unipc} updates, and a final clean prediction. Both branches refresh their K/V cache separately after each block. Appendix~\ref{sec:supp_implementation} gives the weight construction and implementation details.

\paragraph{Evaluation protocol.}
We report five VBench~\cite{huang2024vbench} dimensions. Subject consistency, background consistency, and motion smoothness (AMT~\cite{li2023amt}) assess temporal behavior; aesthetic quality and imaging quality (MUSIQ~\cite{ke2021musiq}) assess visual appearance. All 24 videos per method and backbone are scored. Krea scores average 0--2.0s and 2.5--4.5s equally; LongLive uses 1.5--4.0s. Aggregate scores average the five dimensions equally.

Prompted multimodal large language models (MLLMs) compare candidates under explicit visual criteria and consider details in scene context~\cite{han2025videobench,liu2025uve}. They let us judge whether added texture looks coherent, which inter-frame feature similarity alone does not establish. VBench separately quantifies aspects of appearance and temporal consistency~\cite{huang2024vbench}.

We compare 20 matched triplets of ARLIFT, CineScale, and adapted FreeSwim (ten per backbone; 7s at 16\,fps). For each question, method identities are hidden and candidates randomly assigned to A, B, and C. From six uniformly sampled frames per candidate, each MLLM evaluator selects one video based on detail persistence, image-quality and color consistency, and overall visual impression.

We use three configurations from two MLLM families: Medium and XHigh reasoning for \texttt{GPT~Astra}, and Low reasoning for \texttt{DeepSeek-1017-Flash}. These configurations test sensitivity to evaluator choice; the GPT pair also probes sensitivity to reasoning effort. Each configuration repeats the same 20 triplets over five rounds, yielding 100 selections equally split between backbones. Preference rate is the fraction selecting each method; Appendix~\ref{sec:supp_llm} lists sample IDs and per-backbone results.

We first compare ARLIFT with existing methods using automated preferences, VBench measurements, and matched visual examples. We then analyze reference guidance and temporal memory before examining transfer to bidirectional generation.

\subsection{Comparison with existing methods}
\label{sec:main_results}
Figure~\ref{fig:llm_preference} compares preference rates pooled equally over the two backbones. ARLIFT leads all three evaluator configurations: 76\% with \texttt{GPT~Astra} (Medium), 73\% with \texttt{GPT~Astra} (XHigh), and 49\% with \texttt{DeepSeek-1017-Flash} (Low). The advantage is clearest on LongLive; CineScale receives more votes on Krea in two configurations. FreeSwim receives the fewest votes throughout.

\begin{figure}[!htbp]
  \centering
  \includegraphics[width=\linewidth]{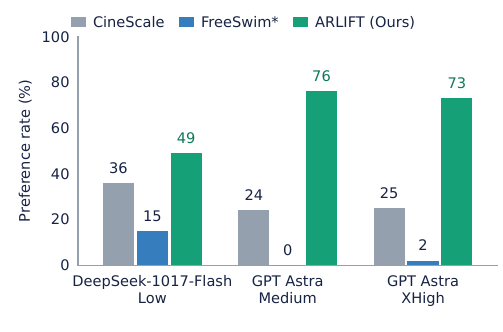}
  \caption{\textbf{ARLIFT leads all three pooled MLLM preference comparisons.} MLLM evaluators judge six uniformly sampled frames per video. Bars show automated preference rates by evaluator configuration; color identifies the method. Each configuration pools 100 selections equally over the two backbones (Appendix~\ref{sec:supp_llm}). $^{*}$FreeSwim is adapted to each backbone.}
  \label{fig:llm_preference}
\end{figure}

Table~\ref{tab:main_comparison} complements the preference study with dimension-specific measurements of visual quality and temporal consistency on each backbone. Ours achieves the highest imaging quality on both Krea (73.8\%) and LongLive (70.1\%). The temporal gains depend on the backbone: Ours leads four of five metrics on LongLive, with background consistency slightly below FreeSwim (97.6\% versus 97.7\%), but does not lead any temporal metric on Krea.

Aggregate scores may not fully capture visible differences in fine detail and scene structure. We therefore interpret them alongside matched visual comparisons (Figures~\ref{fig:detail_comparison} and~\ref{fig:krea_temporal}) and complementary MLLM preferences (Figure~\ref{fig:llm_preference}).

\begin{table*}[p]
  \centering
  \caption{\textbf{ARLIFT achieves the highest imaging quality on both backbones.} Results average 24 videos per method at twice the native width and height. Metrics are percentages (higher is better); Mean averages all five. Bold/underline: best/second best per backbone, including ties. Rankings are descriptive, without significance testing. $^{*}$FreeSwim is adapted to each few-step autoregressive backbone.}
  \label{tab:main_comparison}
  \small
  \setlength{\tabcolsep}{5pt}
  \renewcommand{\arraystretch}{1.17}
  \begin{tabular}{p{0.19\linewidth}|*{6}{>{\centering\arraybackslash}p{\dimexpr(0.81\linewidth-14\tabcolsep-0.4pt)/6\relax}}}
    \toprule
    & \multicolumn{2}{c}{\textbf{Visual quality (\%)}} & \multicolumn{3}{c}{\textbf{Temporal quality (\%)}} & \textbf{Mean (\%)} \\
    \cmidrule(lr){2-3}\cmidrule(lr){4-6}
    \textbf{Method} & \shortstack{\textbf{Imaging}\\\textbf{quality}} & \shortstack{\textbf{Aesthetic}\\\textbf{quality}} &
    \shortstack{\textbf{Subject}\\\textbf{consistency}} & \shortstack{\textbf{Background}\\\textbf{consistency}} & \shortstack{\textbf{Motion}\\\textbf{smoothness}} & \\
    \midrule
    \multicolumn{7}{l}{\textbf{LongLive 2.0 5B}~\cite{longlive2}, $2560\times1408$} \\[2pt]
    LR + interpolation & 68.00 & 57.20 & \underline{97.20} & 97.50 & 99.10 & 83.80 \\
    CineScale~\cite{chen2026cinescale} & \underline{68.70} & \underline{58.90} & 96.30 & 96.30 & 99.10 & \underline{83.90} \\
    FreeSwim$^{*}$~\cite{wu2025freeswim} & 66.00 & 57.70 & 97.10 & \textbf{97.70} & \underline{99.20} & 83.50 \\
    \rowcolor{gray!10}
    \textbf{ARLIFT (Ours)} & \textbf{70.10} & \textbf{59.20} & \textbf{98.50} & \underline{97.60} & \textbf{99.40} & \textbf{85.00} \\
    \midrule
    \multicolumn{7}{l}{\textbf{Krea Realtime 14B}~\cite{krea_realtime}, $1664\times960$} \\[2pt]
    LR + interpolation & 71.30 & \underline{65.20} & \textbf{97.90} & \textbf{97.80} & \underline{98.60} & \underline{86.20} \\
    CineScale~\cite{chen2026cinescale} & \underline{72.70} & \textbf{66.20} & \underline{97.80} & \underline{96.90} & 98.30 & \textbf{86.40} \\
    FreeSwim$^{*}$~\cite{wu2025freeswim} & 70.60 & 63.50 & \textbf{97.90} & \textbf{97.80} & \textbf{98.80} & 85.70 \\
    \rowcolor{gray!10}
    \textbf{ARLIFT (Ours)} & \textbf{73.80} & 65.10 & 97.70 & 96.80 & 98.30 & \textbf{86.40} \\
    \bottomrule
  \end{tabular}
  \par\smallskip
  \begin{minipage}{\linewidth}
    \footnotesize\raggedright
    \textbf{Visual evidence:} detail and texture---Figures~\ref{fig:detail_comparison} and~\ref{fig:krea_temporal}; automated preferences---Figure~\ref{fig:llm_preference}.
  \end{minipage}
\end{table*}

\begin{figure*}[p]
  \centering
  \includegraphics[width=\linewidth]{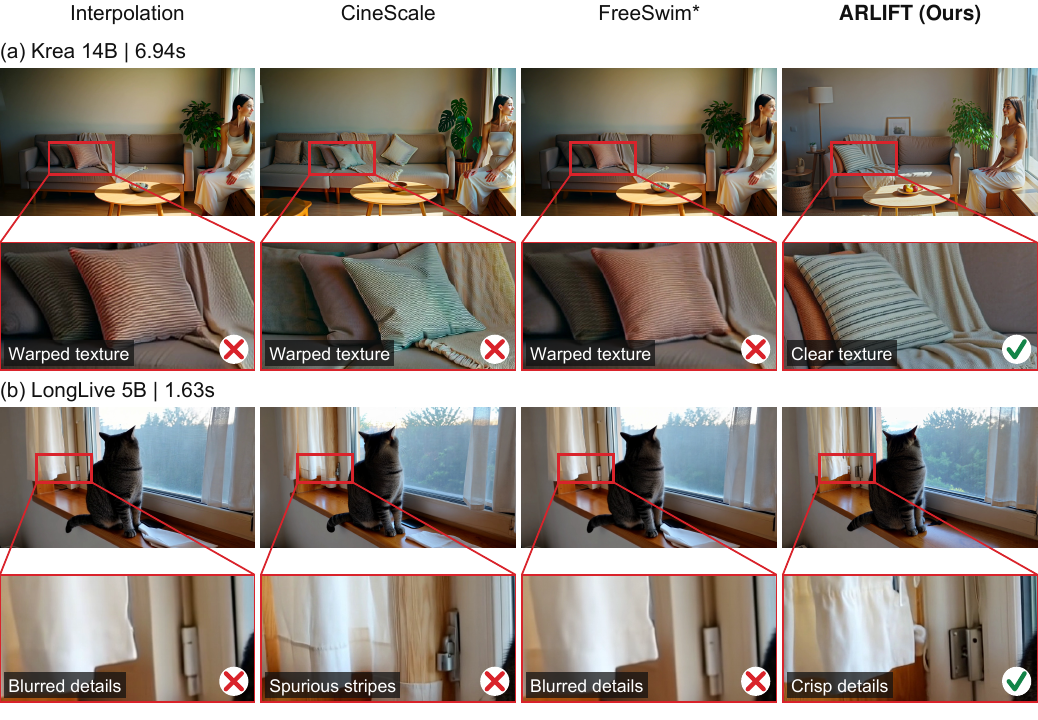}
  \caption{\textbf{Qualitative comparison for Table~\ref{tab:main_comparison}.} Prompts, time points, and crops match within each backbone. Red boxes and lines link pillow and window crops to enlarged views; labels and crosses/checks mark artifacts or retained detail. $^{*}$FreeSwim is adapted to each backbone.}
  \label{fig:detail_comparison}
\end{figure*}

Figure~\ref{fig:detail_comparison} illustrates blurred details and texture artifacts in the baselines at matched times and crop coordinates. In the sofa-pillow region, several baselines produce dense ripple-like textures or smoothed areas, while our result has more distinct stripe boundaries and fabric texture. In the window-corner region, CineScale~\cite{chen2026cinescale} introduces wood-grain-like stripes in the window screen, and interpolation and FreeSwim~\cite{wu2025freeswim} blur the curtain edges. Our result retains clearer fabric folds and hinge details.

Figure~\ref{fig:krea_temporal} shows that both methods retain the coastal layout, while Ours preserves finer foam and sand detail. These visible differences illustrate the appearance judged in the preference study; the VBench scores separately quantify the reported quality dimensions. Appendix~\ref{sec:supp_evaluation} discusses how to interpret the feature-based measurements~\cite{babu2025dynamiceval,han2025videobench}.

\begin{figure}[!htbp]
  \centering
  \includegraphics[width=\linewidth]{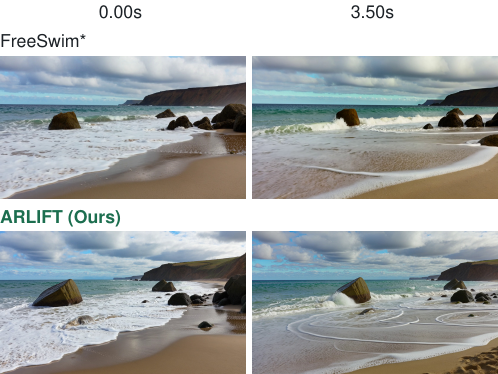}
  \caption{\textbf{Temporal comparison on Krea Realtime 14B.} A selected temporal example accompanying the Krea results in Table~\ref{tab:main_comparison}: FreeSwim$^{*}$ (top) and ARLIFT (bottom) at 0 and 3.5s from the same coastal scene. $^{*}$Adapted to Krea 14B.}
  \label{fig:krea_temporal}
\end{figure}

Relative to the strongest baseline, imaging quality improves by 1.1 percentage points on Krea and 1.4 on LongLive. On Krea, the five-metric mean ties CineScale at the reported precision. These results support better visual appearance, while the temporal scores show that the benefit does not extend uniformly across backbones or metrics.

\subsection{Ablation and analysis}
\label{sec:reference_results}
{\widowpenalty=10000
We ablate four LongLive~\cite{longlive2} configurations on 24 matched prompts at 3.5--4.5s across a block transition (Table~\ref{tab:component_ablation}): LR with bicubic interpolation, HR without the LR branch or LiteMem, LR-guided HR without LiteMem, and full ARLIFT. Variants without LiteMem retain native causal history.\par}

\begin{table}[!htbp]
  \centering
  \caption{\textbf{LiteMem improves temporal quality within LR-guided synthesis.} LongLive 2.0 5B at $2560\times1408$ ($2\times$), reusing the 24 prompts and videos at 3.5--4.5s across a block transition. HR only and LR-guided HR use native causal history without LiteMem. Metrics, units, and rankings follow Table~\ref{tab:main_comparison}; Mean averages the five metrics.}
  \label{tab:component_ablation}
  \vspace{-2pt}
  \small
  \setlength{\tabcolsep}{2pt}
  \renewcommand{\arraystretch}{1.10}
  \begin{tabular}{@{}>{\raggedright\arraybackslash}p{0.23\linewidth}|*{3}{>{\centering\arraybackslash}p{\dimexpr(0.77\linewidth-8\tabcolsep-0.4pt)/4\relax}}>{\columncolor{gray!10}\centering\arraybackslash}p{\dimexpr(0.77\linewidth-8\tabcolsep-0.4pt)/4\relax}@{}}
    \toprule
    \textbf{Metric (\%)} & \shortstack{\textbf{LR +}\\\textbf{interp.}} & \shortstack{\textbf{HR}\\\textbf{only}} & \shortstack{\textbf{LR-guided}\\\textbf{HR}} & \shortstack{\textbf{ARLIFT}\\\textbf{(Ours)}} \\
    \midrule
    \multicolumn{5}{@{}l}{\textit{Visual quality}} \\
    Imaging quality & 66.50 & \textbf{73.30} & 68.80 & \underline{69.70} \\
    Aesthetic quality & 57.30 & \underline{58.50} & \textbf{60.20} & 58.40 \\
    \midrule
    \multicolumn{5}{@{}l}{\textit{Temporal quality}} \\
    Subject consistency & 93.90 & \underline{97.10} & 94.90 & \textbf{98.90} \\
    Background consistency & 95.10 & \underline{96.40} & 95.30 & \textbf{98.10} \\
    Motion smoothness & 98.70 & \underline{99.10} & 98.70 & \textbf{99.30} \\
    \midrule
    Mean & 82.30 & \textbf{84.90} & \underline{83.60} & \textbf{84.90} \\
    \bottomrule
  \end{tabular}
  \par\smallskip
  \begin{minipage}{\linewidth}
    \footnotesize\raggedright
    \mbox{\textbf{Visual evidence:} structure---Figure~\ref{fig:lr_structure_ablation}; temporal retention---Figure~\ref{fig:memory_retention}.}
  \end{minipage}
  \vspace{-3pt}
\end{table}

{\widowpenalty=10000
The full framework also improves imaging quality over LR + interpolation (Table~\ref{tab:component_ablation}). Figure~\ref{fig:lr_structure_ablation} shows LR guidance's structural role with LiteMem disabled in both variants: HR-only generation produces multiple clock faces and two cyclists on disconnected bridge surfaces, whereas LR guidance yields one clock and one cyclist on a continuous bridge.\par}

\begin{figure}[!htbp]
  \centering
  \includegraphics[width=\linewidth]{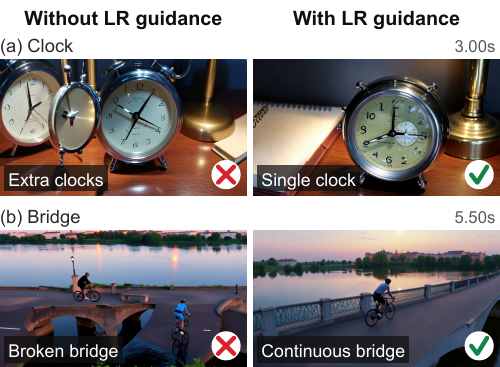}
  \caption{\textbf{Effect of LR guidance on structure.} Comparison of the HR-only and LR-guided HR variants in Table~\ref{tab:component_ablation}, using LongLive 2.0 5B at $2560\times1408$. Both variants retain native causal history and disable LiteMem. The examples show clock duplication and bridge discontinuity without LR guidance.}
  \label{fig:lr_structure_ablation}
\end{figure}

Adding LiteMem to LR-guided HR improves all three temporal metrics and imaging quality but lowers aesthetic quality from 60.2\% to 58.4\% (Table~\ref{tab:component_ablation}). The full framework leads the ablation's temporal metrics but trails HR-only in imaging quality. These results support compact history for guided synthesis, without isolating branch-specific memory contributions.

{\widowpenalty=10000 In the museum comparison (Figure~\ref{fig:memory_retention}), LR + interpolation changes the sculpture's shape, LR-guided HR without LiteMem changes its pose, and HR-only generation changes the skylight. ARLIFT retains the bent posture, hall layout, and upper-window details.\par}

\begin{figure}[!htbp]
  \centering
  \includegraphics[width=\linewidth]{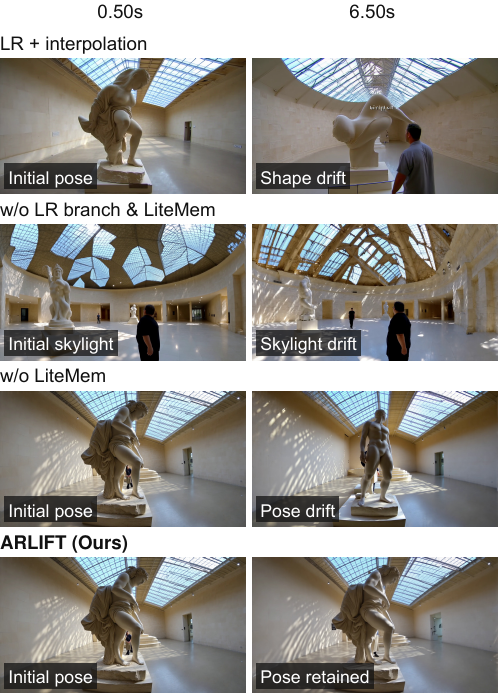}
  \caption{\textbf{Component ablation on LongLive 2.0 5B.} Rows compare the four configurations evaluated in Table~\ref{tab:component_ablation} at 0.5 and 6.5s. Labels identify shape, skylight, and pose changes. Ours retains the bent pose and main hall layout, including the upper windows.}
  \label{fig:memory_retention}
\end{figure}

In both LongLive branches, a multimodal agent routes evicted latent frames to the long-term summary, short-term summary, or both; this variant also updates summaries faster (Appendix~\ref{sec:supp_agent_memory}). Table~\ref{tab:agent_memory} compares it with default LiteMem: both score 85.0\% overall at the reported precision, with small, mixed metric changes. LiteMem remains the default given the limited aggregate gain and extra API calls.

\subsection{Extension to bidirectional generation}
\label{sec:bidirectional_extension}
{\widowpenalty=10000 We also apply ARLIFT's spatial guidance to MiniMax-H3 Ref2VA~\cite{minimax_h3}, using native bidirectional attention without LiteMem. Both configurations share Pika-H3-Flex~\cite{pika_h3_flex} LR drafts, native reference conditioning, and eight HR sampling steps (HF8), with LMS Sharp disabled. Ours uses Gaussian-filtered guidance without NVIDIA IC's task-specific LoRA~\cite{gao2026openh3regenerate2k}. Table~\ref{tab:bidirectional_comparison} reports comparable five-metric means (85.89\% versus 85.84\%), with slightly higher imaging quality for NVIDIA IC.\par}

\newpage
\begin{table}[!htbp]
  \centering
  \caption{\textbf{Agent-guided updates yield a comparable overall score in this evaluation.} LongLive: 24 matched prompts, scored at 1.5--4.0s. Scores are percentages (higher is better); Overall averages five metrics. No significance testing.}
  \label{tab:agent_memory}
  \vspace{-2pt}
  \small
  \setlength{\tabcolsep}{4pt}
  \renewcommand{\arraystretch}{1.1}
  \begin{tabular*}{\linewidth}{@{\extracolsep{\fill}}lcc@{}}
    \toprule
    \textbf{Metric (\%)} & \textbf{LiteMem} & \textbf{w/ agent} \\
    \midrule
    Subject consistency & 98.5 & 98.5 \\
    Background consistency & 97.6 & 97.7 \\
    Motion smoothness & 99.4 & 99.4 \\
    Aesthetic quality & 59.2 & 59.1 \\
    Imaging quality & 70.1 & 70.2 \\
    \midrule
    Overall (mean) & 85.0 & 85.0 \\
    \bottomrule
  \end{tabular*}
  \vspace{-3pt}
\end{table}

\begin{table}[!htbp]
  \centering
  \caption{\textbf{Bidirectional extension on MiniMax-H3.} Both methods upscale 12 shared $1344\times768$ LR drafts to $2688\times1536$ (124 frames at 24\,fps; approximately 5s). Training-free denotes no resolution-specific training. Metrics, units, and ranking conventions follow Table~\ref{tab:main_comparison}; Mean averages the five metrics. Shading identifies ARLIFT.}
  \label{tab:bidirectional_comparison}
  \small
  \setlength{\tabcolsep}{2pt}
  \renewcommand{\arraystretch}{1.10}
  \begin{tabular}{@{}>{\raggedright\arraybackslash}p{0.40\linewidth}|>{\centering\arraybackslash}p{\dimexpr(0.60\linewidth-4\tabcolsep-0.4pt)/2\relax}>{\columncolor{gray!10}\centering\arraybackslash}p{\dimexpr(0.60\linewidth-4\tabcolsep-0.4pt)/2\relax}@{}}
    \toprule
    \textbf{Metric (\%)} & \shortstack{\textbf{NVIDIA IC}\\\cite{gao2026openh3regenerate2k}} & \shortstack{\textbf{ARLIFT}\\\textbf{(Ours)}} \\
    \midrule
    Training-free & \xmark{} & \cmark{} \\
    \midrule
    \multicolumn{3}{@{}l}{\textit{Visual quality}} \\
    Imaging quality & \textbf{72.76} & \underline{72.61} \\
    Aesthetic quality & \underline{62.55} & \textbf{62.64} \\
    \midrule
    \multicolumn{3}{@{}l}{\textit{Temporal quality}} \\
    Subject consistency & \underline{97.80} & \textbf{97.84} \\
    Background consistency & \underline{96.89} & \textbf{97.19} \\
    Motion smoothness & \textbf{99.19} & \textbf{99.19} \\
    \midrule
    Mean & \underline{85.84} & \textbf{85.89} \\
    \bottomrule
  \end{tabular}
\end{table}

\noindent These 12 pairs support transfer of spatial guidance beyond autoregressive generation without resolution-specific training; Appendix~\ref{sec:supp_minimax_ic} shows all matched visual comparisons.

\subsection{Limitation}
{\widowpenalty=10000 Gaussian-filtered guidance may propagate structural errors already present in LR references into HR outputs. The framework requires extra LR generation and separate history maintenance, does not lead on every metric, and retains trade-offs between imaging quality and temporal consistency. Our evaluation remains limited to two autoregressive backbones, the specified scoring windows, and 12 matched comparisons between ARLIFT and NVIDIA IC on a bidirectional backbone.\par}

\clearpage
\enlargethispage{-34pt}

\par
\FloatBarrier
\endgroup
\begin{samepage}
\section{Conclusion}
\label{sec:conclusion}

ARLIFT provides training-free spatial resolution extrapolation for frozen few-step autoregressive video models. After completing LR generation, each block's final clean latent serves as a fixed reference for HR generation. Repeated, decaying Gaussian-filtered residual guidance constrains structure while allowing finer HR appearance. A compact adaptation of MemRoPE~\cite{kim2026memrope} maintains independent branch histories for continuity across blocks. On Krea~\cite{krea_realtime} and LongLive~\cite{longlive2}, ARLIFT outperforms the compared methods in imaging quality, with higher subject-consistency and motion-smoothness scores on LongLive. The LongLive ablations support LiteMem's benefits under LR guidance: higher subject consistency, background consistency, and motion smoothness.

\par
\end{samepage}
\section*{LLM Usage Statement}
We used OpenAI Codex to edit and refine author-produced text, experimental designs and analyses, figures and visual materials, data-related materials, and research ideas, claims, and conclusions. For related work, citations, code, and implementation, we used one-shot or interactive assistance; the authors reviewed, edited, or approved the generated work. We did not provide the full manuscript or major parts of it to an LLM provider to obtain reviewer-style feedback. The authors take full responsibility for all submitted content, including AI-assisted work.

\par
{
    \small

    \bibliographystyle{ieeenat_fullname}
    \bibliography{main}

@article{chen2026cinescale,
  title = {{CineScale}: Tuning-Free High-Resolution Video Generation},
  author = {Chen, Gordon and Qiu, Haonan and Yu, Ning and Huang, Ziqi and Debevec, Paul and Liu, Ziwei},
  journal = {arXiv preprint arXiv:2508.15774},
  year = {2025},
  url = {https://arxiv.org/abs/2508.15774}
}

@inproceedings{wu2025freeswim,
  title = {{FreeSwim}: Revisiting Sliding-Window Attention Mechanisms for Training-Free Ultra-High-Resolution Video Generation},
  author = {Wu, Yunfeng and Song, Jiayi and Tan, Zhenxiong and He, Zihao and Liu, Songhua},
  booktitle = {European Conference on Computer Vision},
  pages = {76--93},
  year = {2026},
  doi = {10.1007/978-3-032-37602-2_5},
  url = {https://link.springer.com/chapter/10.1007/978-3-032-37602-2_5}
}

@inproceedings{kim2026memrope,
  title = {{MemRoPE}: Training-Free Infinite Video Generation via Evolving Memory Tokens},
  author = {Kim, Youngrae and Hu, Qixin and Kuo, C.-C. Jay and Beerel, Peter},
  booktitle = {European Conference on Computer Vision},
  pages = {244--261},
  year = {2026},
  doi = {10.1007/978-3-032-37356-4_14},
  url = {https://link.springer.com/chapter/10.1007/978-3-032-37356-4_14}
}

@inproceedings{yu2025videomar,
  title = {{VideoMAR}: Autoregressive Video Generation with Continuous Tokens},
  author = {Yu, Hu and Gong, Biao and Yuan, Hangjie and Zheng, DanDan and Chai, Weilong and Chen, Jingdong and Zheng, Kecheng and Zhao, Feng},
  booktitle = {Advances in Neural Information Processing Systems},
  volume = {38},
  year = {2025},
  doi = {10.52202/085713-1907},
  url = {https://papers.neurips.cc/paper_files/paper/2025/hash/5255f5dcf1bd6532aed9470bb556c64a-Abstract-Conference.html}
}

@misc{krea_realtime,
  title = {{Krea Realtime 14B}: Real-Time, Long-Form {AI} Video Generation},
  author = {Millon, Erwann},
  year = {2025},
  howpublished = {\url{https://www.krea.ai/blog/krea-realtime-14b}},
  note = {Official model announcement. Accessed November 13, 2026}
}

@article{longlive2,
  title = {{LongLive-2.0}: An {NVFP4} Parallel Infrastructure for Long Video Generation},
  author = {Chen, Yukang and Wang, Luozhou and Huang, Wei and Yang, Shuai and Zhang, Bohan and Xiao, Yicheng and Chu, Ruihang and Mao, Weian and Hu, Qixin and Liu, Shaoteng and Zhao, Yuyang and Mao, Huizi and Chen, Ying-Cong and Xie, Enze and Qi, Xiaojuan and Han, Song},
  journal = {arXiv preprint arXiv:2605.18739},
  year = {2026},
  url = {https://arxiv.org/abs/2605.18739}
}

@inproceedings{zhao2023unipc,
  title = {{UniPC}: A Unified Predictor-Corrector Framework for Fast Sampling of Diffusion Models},
  author = {Zhao, Wenliang and Bai, Lujia and Rao, Yongming and Zhou, Jie and Lu, Jiwen},
  booktitle = {Advances in Neural Information Processing Systems},
  volume = {36},
  year = {2023},
  url = {https://proceedings.neurips.cc/paper_files/paper/2023/hash/9c2aa1e456ea543997f6927295196381-Abstract-Conference.html}
}

@inproceedings{huang2024vbench,
  title = {{VBench}: Comprehensive Benchmark Suite for Video Generative Models},
  author = {Huang, Ziqi and He, Yinan and Yu, Jiashuo and Zhang, Fan and Si, Chenyang and Jiang, Yuming and Zhang, Yuanhan and Wu, Tianxing and Jin, Qingyang and Chanpaisit, Nattapol and Wang, Yaohui and Chen, Xinyuan and Wang, Limin and Lin, Dahua and Qiao, Yu and Liu, Ziwei},
  booktitle = {Proceedings of the IEEE/CVF Conference on Computer Vision and Pattern Recognition},
  year = {2024},
  pages = {21807--21818},
  url = {https://openaccess.thecvf.com/content/CVPR2024/html/Huang_VBench_Comprehensive_Benchmark_Suite_for_Video_Generative_Models_CVPR_2024_paper.html}
}

@inproceedings{ho2020ddpm,
  title = {Denoising Diffusion Probabilistic Models},
  author = {Ho, Jonathan and Jain, Ajay and Abbeel, Pieter},
  booktitle = {Advances in Neural Information Processing Systems},
  volume = {33},
  year = {2020},
  url = {https://proceedings.neurips.cc/paper/2020/hash/4c5bcfec8584af0d967f1ab10179ca4b-Abstract.html}
}

@inproceedings{ho2022video,
  title = {Video Diffusion Models},
  author = {Ho, Jonathan and Salimans, Tim and Gritsenko, Alexey and Chan, William and Norouzi, Mohammad and Fleet, David J.},
  booktitle = {Advances in Neural Information Processing Systems},
  volume = {35},
  year = {2022},
  url = {https://proceedings.neurips.cc/paper/2022/hash/39235c56aef13fb05a6adc95eb9d8d66-Abstract-Conference.html}
}

@inproceedings{rombach2022ldm,
  title = {High-Resolution Image Synthesis with Latent Diffusion Models},
  author = {Rombach, Robin and Blattmann, Andreas and Lorenz, Dominik and Esser, Patrick and Ommer, Bj{\"o}rn},
  booktitle = {Proceedings of the IEEE/CVF Conference on Computer Vision and Pattern Recognition},
  pages = {10684--10695},
  year = {2022},
  url = {https://openaccess.thecvf.com/content/CVPR2022/html/Rombach_High-Resolution_Image_Synthesis_With_Latent_Diffusion_Models_CVPR_2022_paper.html}
}

@inproceedings{blattmann2023videoldm,
  title = {Align Your Latents: High-Resolution Video Synthesis with Latent Diffusion Models},
  author = {Blattmann, Andreas and Rombach, Robin and Ling, Huan and Dockhorn, Tim and Kim, Seung Wook and Fidler, Sanja and Kreis, Karsten},
  booktitle = {Proceedings of the IEEE/CVF Conference on Computer Vision and Pattern Recognition},
  pages = {22563--22575},
  year = {2023},
  url = {https://openaccess.thecvf.com/content/CVPR2023/html/Blattmann_Align_Your_Latents_High-Resolution_Video_Synthesis_With_Latent_Diffusion_Models_CVPR_2023_paper.html}
}

@inproceedings{vaswani2017attention,
  title = {Attention Is All You Need},
  author = {Vaswani, Ashish and Shazeer, Noam and Parmar, Niki and Uszkoreit, Jakob and Jones, Llion and Gomez, Aidan N. and Kaiser, {\L}ukasz and Polosukhin, Illia},
  booktitle = {Advances in Neural Information Processing Systems},
  volume = {30},
  year = {2017},
  url = {https://proceedings.neurips.cc/paper/2017/hash/3f5ee243547dee91fbd053c1c4a845aa-Abstract.html}
}

@inproceedings{peebles2023dit,
  title = {Scalable Diffusion Models with Transformers},
  author = {Peebles, William and Xie, Saining},
  booktitle = {Proceedings of the IEEE/CVF International Conference on Computer Vision},
  pages = {4195--4205},
  year = {2023},
  url = {https://openaccess.thecvf.com/content/ICCV2023/html/Peebles_Scalable_Diffusion_Models_with_Transformers_ICCV_2023_paper.html}
}

@inproceedings{yin2025causvid,
  title = {From Slow Bidirectional to Fast Autoregressive Video Diffusion Models},
  author = {Yin, Tianwei and Zhang, Qiang and Zhang, Richard and Freeman, William T. and Durand, Fr{\'e}do and Shechtman, Eli and Huang, Xun},
  booktitle = {Proceedings of the IEEE/CVF Conference on Computer Vision and Pattern Recognition},
  pages = {22963--22974},
  year = {2025},
  url = {https://openaccess.thecvf.com/content/CVPR2025/html/Yin_From_Slow_Bidirectional_to_Fast_Autoregressive_Video_Diffusion_Models_CVPR_2025_paper.html}
}

@inproceedings{huang2025selfforcing,
  title = {Self Forcing: Bridging the Train-Test Gap in Autoregressive Video Diffusion},
  author = {Huang, Xun and Li, Zhengqi and He, Guande and Zhou, Mingyuan and Shechtman, Eli},
  booktitle = {Advances in Neural Information Processing Systems},
  volume = {38},
  year = {2025},
  url = {https://proceedings.neurips.cc/paper_files/paper/2025/hash/f4823f831af67a3ef15e41a85434422a-Abstract-Conference.html}
}

@inproceedings{chen2024diffusionforcing,
  title = {Diffusion Forcing: Next-Token Prediction Meets Full-Sequence Diffusion},
  author = {Chen, Boyuan and Mart{\'i} Mons{\'o}, Diego and Du, Yilun and Simchowitz, Max and Tedrake, Russ and Sitzmann, Vincent},
  booktitle = {Advances in Neural Information Processing Systems},
  volume = {37},
  year = {2024},
  url = {https://proceedings.neurips.cc/paper_files/paper/2024/hash/2aee1c4159e48407d68fe16ae8e6e49e-Abstract-Conference.html}
}

@inproceedings{yang2026longlive,
  title = {{LongLive}: Real-Time Interactive Long Video Generation},
  author = {Yang, Shuai and Huang, Wei and Chu, Ruihang and Xiao, Yicheng and Zhao, Yuyang and Wang, Xianbang and Li, Muyang and Xie, Enze and Chen, Yingcong and Lu, Yao and Han, Song and Chen, Yukang},
  booktitle = {International Conference on Learning Representations},
  year = {2026},
  url = {https://proceedings.iclr.cc/paper_files/paper/2026/hash/91a1610c6ed9e02d33f826b46f472b92-Abstract-Conference.html}
}

@inproceedings{zhang2025framepack,
  title = {Frame Context Packing and Drift Prevention in Next-Frame-Prediction Video Diffusion Models},
  author = {Zhang, Lvmin and Cai, Shengqu and Li, Muyang and Wetzstein, Gordon and Agrawala, Maneesh},
  booktitle = {Advances in Neural Information Processing Systems},
  volume = {38},
  year = {2025},
  url = {https://proceedings.neurips.cc/paper_files/paper/2025/hash/2bde8fef08f7ebe42b584266cbcfc909-Abstract-Conference.html}
}

@inproceedings{bar2023multidiffusion,
  title = {{MultiDiffusion}: Fusing Diffusion Paths for Controlled Image Generation},
  author = {Bar-Tal, Omer and Yariv, Lior and Lipman, Yaron and Dekel, Tali},
  booktitle = {Proceedings of the 40th International Conference on Machine Learning},
  volume = {202},
  pages = {1737--1752},
  year = {2023},
  url = {https://proceedings.mlr.press/v202/bar-tal23a.html}
}

@inproceedings{he2024scalecrafter,
  title = {{ScaleCrafter}: Tuning-Free Higher-Resolution Visual Generation with Diffusion Models},
  author = {He, Yingqing and Yang, Shaoshu and Chen, Haoxin and Cun, Xiaodong and Xia, Menghan and Zhang, Yong and Wang, Xintao and He, Ran and Chen, Qifeng and Shan, Ying},
  booktitle = {International Conference on Learning Representations},
  year = {2024},
  url = {https://proceedings.iclr.cc/paper_files/paper/2024/hash/a39ab46bf619ada0e90ceed846648a81-Abstract-Conference.html}
}

@inproceedings{du2024demofusion,
  title = {{DemoFusion}: Democratising High-Resolution Image Generation with No \$\$\$},
  author = {Du, Ruoyi and Chang, Dongliang and Hospedales, Timothy and Song, Yi-Zhe and Ma, Zhanyu},
  booktitle = {Proceedings of the IEEE/CVF Conference on Computer Vision and Pattern Recognition},
  pages = {6159--6168},
  year = {2024},
  url = {https://openaccess.thecvf.com/content/CVPR2024/html/Du_DemoFusion_Democratising_High-Resolution_Image_Generation_With_No__CVPR_2024_paper.html}
}

@inproceedings{huang2024fouriscale,
  title = {{FouriScale}: A Frequency Perspective on Training-Free High-Resolution Image Synthesis},
  author = {Huang, Linjiang and Fang, Rongyao and Zhang, Aiping and Song, Guanglu and Liu, Si and Liu, Yu and Li, Hongsheng},
  booktitle = {European Conference on Computer Vision},
  year = {2024},
  url = {https://www.ecva.net/papers/eccv_2024/papers_ECCV/papers/01879.pdf}
}

@inproceedings{choi2021ilvr,
  title = {{ILVR}: Conditioning Method for Denoising Diffusion Probabilistic Models},
  author = {Choi, Jooyoung and Kim, Sungwon and Jeong, Yonghyun and Gwon, Youngjune and Yoon, Sungroh},
  booktitle = {Proceedings of the IEEE/CVF International Conference on Computer Vision},
  pages = {14367--14376},
  year = {2021},
  url = {https://openaccess.thecvf.com/content/ICCV2021/html/Choi_ILVR_Conditioning_Method_for_Denoising_Diffusion_Probabilistic_Models_ICCV_2021_paper.html}
}

@inproceedings{song2021ddim,
  title = {Denoising Diffusion Implicit Models},
  author = {Song, Jiaming and Meng, Chenlin and Ermon, Stefano},
  booktitle = {International Conference on Learning Representations},
  year = {2021},
  url = {https://arxiv.org/abs/2010.02502}
}

@inproceedings{salimans2022progressive,
  title = {Progressive Distillation for Fast Sampling of Diffusion Models},
  author = {Salimans, Tim and Ho, Jonathan},
  booktitle = {International Conference on Learning Representations},
  year = {2022},
  url = {https://arxiv.org/abs/2202.00512}
}

@inproceedings{song2023consistency,
  title = {Consistency Models},
  author = {Song, Yang and Dhariwal, Prafulla and Chen, Mark and Sutskever, Ilya},
  booktitle = {Proceedings of the 40th International Conference on Machine Learning},
  volume = {202},
  pages = {32211--32252},
  year = {2023},
  url = {https://proceedings.mlr.press/v202/song23a.html}
}

@article{su2024roformer,
  title = {{RoFormer}: Enhanced Transformer with Rotary Position Embedding},
  author = {Su, Jianlin and Ahmed, Murtadha and Lu, Yu and Pan, Shengfeng and Bo, Wen and Liu, Yunfeng},
  journal = {Neurocomputing},
  volume = {568},
  pages = {127063},
  year = {2024},
  doi = {10.1016/j.neucom.2023.127063},
  url = {https://www.sciencedirect.com/science/article/abs/pii/S0925231223011864}
}

@inproceedings{caron2021dino,
  title = {Emerging Properties in Self-Supervised Vision Transformers},
  author = {Caron, Mathilde and Touvron, Hugo and Misra, Ishan and J{\'e}gou, Herv{\'e} and Mairal, Julien and Bojanowski, Piotr and Joulin, Armand},
  booktitle = {Proceedings of the IEEE/CVF International Conference on Computer Vision},
  pages = {9650--9660},
  year = {2021},
  url = {https://openaccess.thecvf.com/content/ICCV2021/html/Caron_Emerging_Properties_in_Self-Supervised_Vision_Transformers_ICCV_2021_paper.html}
}

@inproceedings{radford2021clip,
  title = {Learning Transferable Visual Models from Natural Language Supervision},
  author = {Radford, Alec and Kim, Jong Wook and Hallacy, Chris and Ramesh, Aditya and Goh, Gabriel and Agarwal, Sandhini and Sastry, Girish and Askell, Amanda and Mishkin, Pamela and Clark, Jack and Krueger, Gretchen and Sutskever, Ilya},
  booktitle = {Proceedings of the 38th International Conference on Machine Learning},
  volume = {139},
  pages = {8748--8763},
  year = {2021},
  url = {https://proceedings.mlr.press/v139/radford21a.html}
}

@inproceedings{li2023amt,
  title = {{AMT}: All-Pairs Multi-Field Transforms for Efficient Frame Interpolation},
  author = {Li, Zhen and Zhu, Zuo-Liang and Han, Ling-Hao and Hou, Qibin and Guo, Chun-Le and Cheng, Ming-Ming},
  booktitle = {Proceedings of the IEEE/CVF Conference on Computer Vision and Pattern Recognition},
  pages = {9801--9810},
  year = {2023},
  url = {https://openaccess.thecvf.com/content/CVPR2023/html/Li_AMT_All-Pairs_Multi-Field_Transforms_for_Efficient_Frame_Interpolation_CVPR_2023_paper.html}
}

@inproceedings{ke2021musiq,
  title = {{MUSIQ}: Multi-Scale Image Quality Transformer},
  author = {Ke, Junjie and Wang, Qifei and Wang, Yilin and Milanfar, Peyman and Yang, Feng},
  booktitle = {Proceedings of the IEEE/CVF International Conference on Computer Vision},
  pages = {5148--5157},
  year = {2021},
  url = {https://openaccess.thecvf.com/content/ICCV2021/html/Ke_MUSIQ_Multi-Scale_Image_Quality_Transformer_ICCV_2021_paper.html}
}

@inproceedings{paszke2019pytorch,
  title = {{PyTorch}: An Imperative Style, High-Performance Deep Learning Library},
  author = {Paszke, Adam and Gross, Sam and Massa, Francisco and Lerer, Adam and Bradbury, James and Chanan, Gregory and Killeen, Trevor and Lin, Zeming and Gimelshein, Natalia and Antiga, Luca and Desmaison, Alban and K{\"o}pf, Andreas and Yang, Edward and DeVito, Zachary and Raison, Martin and Tejani, Alykhan and Chilamkurthy, Sasank and Steiner, Benoit and Fang, Lu and Bai, Junjie and Chintala, Soumith},
  booktitle = {Advances in Neural Information Processing Systems},
  volume = {32},
  year = {2019},
  url = {https://proceedings.neurips.cc/paper_files/paper/2019/hash/bdbca288fee7f92f2bfa9f7012727740-Abstract.html}
}

@inproceedings{dao2024flashattention2,
  title = {{FlashAttention-2}: Faster Attention with Better Parallelism and Work Partitioning},
  author = {Dao, Tri},
  booktitle = {International Conference on Learning Representations},
  year = {2024},
  url = {https://proceedings.iclr.cc/paper_files/paper/2024/hash/98ed250b203d1ac6b24bbcf263e3d4a7-Abstract-Conference.html}
}

@article{babu2025dynamiceval,
  title = {A Closer Look at Evaluation of Text-to-Video Models Under Camera Motion},
  author = {Babu, Nithin C. and Mahapatra, Aniruddha and Rangwani, Harsh and Soundararajan, Rajiv and Kulkarni, Kuldeep},
  journal = {arXiv preprint arXiv:2510.07441},
  year = {2025},
  note = {Accepted at WACV 2027},
  url = {https://arxiv.org/abs/2510.07441}
}

@inproceedings{han2025videobench,
  title = {{Video-Bench}: Human-Aligned Video Generation Benchmark},
  author = {Han, Hui and Li, Siyuan and Chen, Jiaqi and Yuan, Yiwen and Wu, Yuling and Deng, Yufan and Leong, Chak Tou and Du, Hanwen and Fu, Junchen and Li, Youhua and Zhang, Jie and Zhang, Chi and Li, Li-jia and Ni, Yongxin},
  booktitle = {Proceedings of the IEEE/CVF Conference on Computer Vision and Pattern Recognition},
  pages = {18858--18868},
  year = {2025},
  url = {https://openaccess.thecvf.com/content/CVPR2025/html/Han_Video-Bench_Human-Aligned_Video_Generation_Benchmark_CVPR_2025_paper.html}
}

@misc{minimax_h3,
  author = {{MiniMax}},
  title = {{MiniMax-H3}},
  year = {2026},
  howpublished = {\url{https://huggingface.co/MiniMaxAI/MiniMax-H3}},
  note = {Official model release. Accessed November 13, 2026}
}

@misc{pika_h3_flex,
  author = {{Pika Research}},
  title = {{Pika H3 Flex} Technical Deep Dive},
  year = {2026},
  howpublished = {\url{https://pika.art/blog/pika-h3-flex-research}},
  note = {Official technical report. Accessed November 13, 2026}
}

@misc{gao2026openh3regenerate2k,
  author = {Gao, Sensen and Liu, Haozhe and Li, Yitong and Li, Haopeng and Ye, Tian and Bian, Jia-Wang and Han, Song and Xie, Enze},
  title = {{Open-H3-Regenerate-2K}: High-Resolution Video Refinement with Few-Step Diffusion},
  year = {2026},
  howpublished = {\url{https://nvlabs.github.io/Sana/Open-H3-Regenerate-2K/}},
  note = {IC version. Accessed November 13, 2026}
}

@inproceedings{he2024videoscore,
  title = {{VideoScore}: Building Automatic Metrics to Simulate Fine-grained Human Feedback for Video Generation},
  author = {He, Xuan and Jiang, Dongfu and Zhang, Ge and Ku, Max and Soni, Achint and Siu, Sherman and Chen, Haonan and Chandra, Abhranil and Jiang, Ziyan and Arulraj, Aaran and Wang, Kai and Do, Quy Duc and Ni, Yuansheng and Lyu, Bohan and Narsupalli, Yaswanth and Fan, Rongqi and Lyu, Zhiheng and Lin, Bill Yuchen and Chen, Wenhu},
  booktitle = {Proceedings of the 2024 Conference on Empirical Methods in Natural Language Processing},
  year = {2024},
  pages = {2105--2123},
  doi = {10.18653/v1/2024.emnlp-main.127},
  url = {https://aclanthology.org/2024.emnlp-main.127/}
}

@inproceedings{sun2025t2vcompbench,
  title = {{T2V-CompBench}: A Comprehensive Benchmark for Compositional Text-to-video Generation},
  author = {Sun, Kaiyue and Huang, Kaiyi and Liu, Xian and Wu, Yue and Xu, Zihan and Li, Zhenguo and Liu, Xihui},
  booktitle = {Proceedings of the IEEE/CVF Conference on Computer Vision and Pattern Recognition},
  year = {2025},
  pages = {8406--8416},
  url = {https://openaccess.thecvf.com/content/CVPR2025/html/Sun_T2V-CompBench_A_Comprehensive_Benchmark_for_Compositional_Text-to-video_Generation_CVPR_2025_paper.html}
}

@inproceedings{wu2024videoprefer,
  title = {Boosting Text-to-Video Generative Model with {MLLMs} Feedback},
  author = {Wu, Xun and Huang, Shaohan and Wang, Guolong and Xiong, Jing and Wei, Furu},
  booktitle = {Advances in Neural Information Processing Systems},
  volume = {37},
  year = {2024},
  url = {https://proceedings.neurips.cc/paper_files/paper/2024/hash/fbe2b2f74a2ece8070d8fb073717bda6-Abstract-Conference.html}
}

@inproceedings{tong2025mjvideo,
  title = {{MJ-Video}: Benchmarking and Rewarding Video Generation with Fine-Grained Video Preference},
  author = {Tong, Haibo and Wang, Zhaoyang and Chen, Zhaorun and Ji, Haonian and Qiu, Shi and Han, Siwei and Geng, Kexin and Xue, Zhongkai and Zhou, Yiyang and Xia, Peng and Ding, Mingyu and Rafailov, Rafael and Finn, Chelsea and Yao, Huaxiu},
  booktitle = {Advances in Neural Information Processing Systems},
  volume = {38},
  year = {2025},
  url = {https://proceedings.neurips.cc/paper_files/paper/2025/hash/71ad539a57b1fd49b19e5c80070cb8b9-Abstract-Conference.html}
}

@inproceedings{liu2025uve,
  title = {{UVE}: Are {MLLMs} Unified Evaluators for {AI}-Generated Videos?},
  author = {Liu, Yuanxin and Zhu, Rui and Ren, Shuhuai and Wang, Jiacong and Guo, Haoyuan and Sun, Xu and Jiang, Lu},
  booktitle = {NeurIPS},
  year = {2025},
  url = {https://proceedings.neurips.cc/paper_files/paper/2025/hash/1874f129f231fad431dd40119e3bd6af-Abstract-Datasets_and_Benchmarks_Track.html}
}

@article{yang2025videogeneval,
  title = {{VideoGen-Eval}: Agent-based System for Video Generation Evaluation},
  author = {Yang, Yuhang and Fan, Ke and Sun, Shangkun and Li, Hongxiang and Zeng, Ailing and Han, Feilin and Zhai, Wei and Liu, Wei and Cao, Yang and Zha, Zheng-Jun},
  journal = {arXiv preprint arXiv:2503.23452},
  year = {2025},
  url = {https://arxiv.org/abs/2503.23452}
}

@inproceedings{liu2025videoreward,
  title = {Improving Video Generation with Human Feedback},
  author = {Liu, Jie and Liu, Gongye and Liang, Jiajun and Yuan, Ziyang and Liu, Xiaokun and Zheng, Mingwu and Wu, Xiele and Wang, Qiulin and Xia, Menghan and Wang, Xintao and Liu, Xiaohong and Yang, Fei and Wan, Pengfei and Zhang, Di and Gai, Kun and Yang, Yujiu and Ouyang, Wanli},
  booktitle = {NeurIPS},
  year = {2025},
  url = {https://proceedings.neurips.cc/paper_files/paper/2025/hash/76227feb18ea0ee40bd15cf02c33e18e-Abstract-Conference.html}
}

@article{zheng2025vbench2,
  title = {{VBench-2.0}: Advancing Video Generation Benchmark Suite for Intrinsic Faithfulness},
  author = {Zheng, Dian and Huang, Ziqi and Liu, Hongbo and Zou, Kai and He, Yinan and Zhang, Fan and Gu, Lulu and Zhang, Yuanhan and He, Jingwen and Zheng, Wei-Shi and Qiao, Yu and Liu, Ziwei},
  journal = {arXiv preprint arXiv:2503.21755},
  year = {2025},
  url = {https://arxiv.org/abs/2503.21755}
}

@inproceedings{ling2025vmbench,
  title = {{VMBench}: A Benchmark for Perception-Aligned Video Motion Generation},
  author = {Ling, Xinran and Zhu, Chen and Wu, Meiqi and Li, Hangyu and Feng, Xiaokun and Yang, Cundian and Hao, Aiming and Zhu, Jiashu and Wu, Jiahong and Chu, Xiangxiang},
  booktitle = {ICCV},
  year = {2025},
  url = {https://openaccess.thecvf.com/content/ICCV2025/html/Ling_VMBench_A_Benchmark_for_Perception-Aligned_Video_Motion_Generation_ICCV_2025_paper.html}
}
}

\StopMainPaperContentsExport
\clearpage
\onecolumn
\raggedbottom
\suppressfloats[t]
\begin{nolinenumbers}
\begingroup
\centering
\Large
\textbf{\thetitle}\par
\vspace{0.5em}
{\large\PublicAuthorBlock\par}
\vspace{0.5em}
Supplementary Material\par
\vspace{1.0em}
\endgroup
\end{nolinenumbers}
\addtocontents{toc}{\protect\clearpage\protect\CompactAppendixOutline\protect\setcounter{tocdepth}{2}\protect\noindent\protect\textbf{Appendix}\protect\par\protect\nopagebreak\protect\smallskip}
\begingroup
\setcounter{tocdepth}{4}
\makeatletter
\renewcommand*{\l@paragraph}{\@dottedtocline{4}{3.8em}{0em}}
\makeatother
\renewcommand{\contentsname}{Contents}
\hypersetup{linktoc=all}
\tableofcontents
\endgroup
\appendix
\setcounter{table}{0}
\setcounter{figure}{0}
\setcounter{equation}{0}
\renewcommand{\thetable}{S\arabic{table}}
\renewcommand{\thefigure}{S\arabic{figure}}
\renewcommand{\theequation}{S\arabic{equation}}
\captionsetup{hypcap=false}

\section{Vocabulary and notation}
\label{sec:supp_vocabulary}

Table~\ref{tab:supp_vocabulary} collects the terms and symbols used in the main paper and this appendix. Bold symbols denote latent tensors, cached states, or the indicated operators; scalar indices and coefficients remain plain. The block and history notation describes the autoregressive formulation. The MiniMax-H3 extension uses the spatial guidance with bidirectional attention and no LiteMem.

\begin{nolinenumbers}
\begingroup
\small
\setlength{\tabcolsep}{5pt}
\renewcommand{\arraystretch}{1.16}
\setlength{\LTcapwidth}{\linewidth}
\begin{longtable}[l]{@{}>{\raggedright\arraybackslash}p{0.29\linewidth}>{\raggedright\arraybackslash}p{\dimexpr0.71\linewidth-2\tabcolsep\relax}@{}}
\caption{\textbf{Vocabulary and notation used throughout the paper.} Diagram aliases and shortened table labels are identified explicitly.}
\label{tab:supp_vocabulary}\\
\toprule
\textbf{Term or symbol} & \textbf{Meaning} \\
\midrule
\endfirsthead
\multicolumn{2}{@{}l@{}}{\textbf{Table~\thetable{} (continued)}}\\
\toprule
\textbf{Term or symbol} & \textbf{Meaning} \\
\midrule
\endhead
\midrule
\multicolumn{2}{r@{}}{Continued on next page}\\
\endfoot
\bottomrule
\endlastfoot
\multicolumn{2}{@{}l@{}}{\textbf{Terms and abbreviations}}\\*
\midrule
ARLIFT (Ours) & The proposed framework; ``ARLIFT (Ours)'' is its label in comparisons, with ``full'' or ``training-free'' added where the configuration matters. In the MiniMax-H3 experiment, it denotes the spatial-guidance extension without LiteMem. \\
Training-free resolution extrapolation & Generation beyond a backbone's native spatial resolution without updating its pretrained weights or adding resolution-specific training. \\
LR; HR & Low resolution and high resolution; superscripts $L$ and $H$ identify the corresponding generation branches. \\
Spatial scale ($2\times$, $3\times$) & The multiplier applied to both native width and native height; $2\times$ therefore gives four times as many pixels per frame. \\
AR; temporal block & Autoregressive generation proceeds through consecutive blocks of latent video frames, each conditioned on its branch's completed history. \\
Prediction stage & One clean-latent prediction used during generation. It excludes the separate cache-refresh pass. \\
Sampler update & The native sampler's transition between sampling states. Its count need not equal the number of clean-latent predictions. \\
Cache refresh & A separate zero-noise forward pass that updates K/V from a completed block. Its predicted output is discarded; the overview diagram calls it ``Clean-KV refresh.'' \\
Block-final low-frequency guidance & Gaussian-filtered correction of the HR clean-latent estimate toward a fixed, upsampled block-final LR reference. Also called LR or cross-resolution guidance. \\
LiteMem & The adopted compact MemRoPE configuration: one first-frame anchor, two summaries, and four recent latent-frame K/V slots per branch after initialization. \\
Memory routing & Assignment of evicted frames to long- and short-term summaries; explored with a multimodal agent in both branches and increased summary update weights. \\
K/V; RoPE; EMA & Attention keys and values; rotary positional encoding; exponential moving average, used for the long- and short-term summaries. \\
VAE; LLM; MLLM & Variational autoencoder; large language model; multimodal large language model. MLLM evaluators assess visual preferences; a multimodal agent is used for exploratory memory routing. \\
LR + interpolation & Bicubic interpolation of the decoded LR output; this baseline omits the HR branch and differs from bilinear latent upsampling in the guidance path. \\
Krea; LongLive & Krea Realtime 14B and LongLive 2.0 5B, also shortened to Krea 14B and LongLive 5B in figures and tables. \\
MiniMax-H3 & MiniMax-H3 Ref2VA, the backbone used for the bidirectional extension. \\
FreeSwim$^{*}$ & The backbone-adapted FreeSwim baseline; the asterisk identifies the adaptation in comparison figures and tables. \\
NVIDIA IC & NVIDIA's Open-H3-Regenerate-2K-IC baseline, which uses a task-specific LoRA for high-resolution refinement. \\
Overall (mean) & The equally weighted mean of subject consistency, background consistency, motion smoothness, aesthetic quality, and imaging quality. It excludes generation time and MLLM preference rates. \\
\midrule
\multicolumn{2}{@{}l@{}}{\textbf{Sampling and guidance symbols}}\\*
\midrule
$b$; $B$ & Temporal block index; total number of blocks, labeled $1,\ldots,B$ in the overview diagram. \\
$k\in\{1,\ldots,N\}$; $N$ & Prediction-stage index; number of generation predictions per block. $N=5$ for the reported Krea and LongLive runs. FreeSwim's native stage indices are explicitly zero-based. \\
$q\in\{L,H\}$ & Branch index, with $L$ for LR and $H$ for HR. \\
$\hat{\mathbf{z}}^q_{0,b,k}$ & Clean-latent estimate for branch $q$, block $b$, and prediction stage $k$. The subscript $0$ identifies the clean target, not the current sampler timestep. \\
$\operatorname{Up}_{\mathrm{lat}}$ & Bilinear spatial upsampling in latent space, with the temporal dimension unchanged. \\
$\mathbf{r}_b$ & Fixed HR-grid reference obtained by upsampling $\hat{\mathbf{z}}^L_{0,b,N}$. It contains all latent frames of the corresponding LR block. \\
$\mathbf{r}_b-\hat{\mathbf{z}}^H_{0,b,k}$ & Reference residual, recomputed at each guided HR prediction stage even though $\mathbf{r}_b$ is fixed. \\
$\widetilde{\mathbf{z}}^H_{0,b,k}$ & HR clean-latent estimate after reference correction, passed to the native sampler or retained as the final prediction. \\
$\boldsymbol{\mathcal{G}}_{\sigma_G}$; $\sigma_G$ & Spatial Gaussian-filtering operator; its standard deviation in HR latent pixels. Filtering acts independently on each frame and channel. \\
$\lambda_k$; $\boldsymbol{\lambda}$ & Scalar guidance weight at stage $k$; the vector of stage weights, repeated for every block in the autoregressive runs. \\
$t_j$; $\sigma_j=t_j/1000$ & Krea sampler timestep and normalized noise level used to construct the fixed guidance schedule. The noise level $\sigma_j$ differs from the filter width $\sigma_G$. \\
$\mathbf{h}$; $\mathbf{I}$ & Shorthand for the current HR estimate $\hat{\mathbf{z}}^H_{0,b,k}$; identity operator in the guidance decomposition. The diagram uses $\widetilde{\mathbf{h}}$ for the corrected estimate and ``Final'' for the final HR output. \\
$\theta$; $D$ & Frozen backbone parameters and latent-to-pixel decoder, as labeled in the overview diagram. \\
\midrule
\multicolumn{2}{@{}l@{}}{\textbf{Temporal-history symbols}}\\*
\midrule
$\boldsymbol{\mathcal{H}}_b^q$ & Branch $q$'s history after block $b$, used as context for the next block. The overview diagram abbreviates the complete branch histories as $\mathbf{M}^{L}$ and $\mathbf{M}^{H}$. \\
$\mathbf{A}^q$ & The first-frame anchor slot for branch $q$. \\
$\mathbf{M}_b^{q,u}$; $u\in\{\ell,s\}$ & A summary slot after block $b$; $\ell$ and $s$ identify the long- and short-term summaries. These are components of the history, not the complete histories denoted by the diagram's $\mathbf{M}^{L}$ and $\mathbf{M}^{H}$. \\
$\mathbf{R}_{b,i}^q$; $i\in\{1,\ldots,4\}$ & The four recent latent-frame K/V slots after block $b$. \\
$\overline{\mathbf{E}}_b^q$ & Evicted history pooled over temporal and spatial dimensions and broadcast to a summary slot. Keys and values are processed separately. \\
$\alpha_u$ & Weight on newly pooled information in summary $u$; $1-\alpha_u$ weights the previous summary. \\
\end{longtable}
\endgroup
\end{nolinenumbers}

\section{Implementation details}
\label{sec:supp_implementation}

\paragraph{Hardware and precision.}
The $2\times$ experiments on Krea and LongLive use two NVIDIA H100 GPUs per video through tensor parallelism, with 40 CPU cores requested per node and approximately 64\,GiB of visible memory per GPU. Both generation environments pin Python 3.11, PyTorch 2.8.0+cu128~\cite{paszke2019pytorch}, TorchVision 0.23.0+cu128, and FlashAttention 2.8.3~\cite{dao2024flashattention2}. Table~\ref{tab:supp_settings} lists backbone-specific settings.

\begin{center}
\begin{minipage}{\linewidth}
\centering
\captionof{table}{\textbf{Backbone settings and scoring windows.} Generation settings are shared by both evaluations; their scoring windows are listed separately.}
\label{tab:supp_settings}
\small
\setlength{\tabcolsep}{3pt}
\renewcommand{\arraystretch}{1.12}
\begin{tabular}{@{}lcc@{}}
\toprule
Setting & Krea 14B & LongLive 5B \\
\midrule
Native resolution & $832\times480$ & $1280\times704$ \\
$2\times$ output & $1664\times960$ & $2560\times1408$ \\
$3\times$ showcase & $2496\times1440$ & $3840\times2112$ \\
Latent frames/block & 3 & 8 \\
Denoiser / text & BF16 & BF16 \\
VAE & FP16 & BF16 \\
Main times (s) & \shortstack{$0$--$2.0$\\$2.5$--$4.5$} & $1.5$--$4.0$ \\
Main frames (0-based) & \shortstack{$0$--$31$\\$40$--$71$} & $24$--$63$ \\
Ablation times (s) & -- & $3.5$--$4.5$ \\
\bottomrule
\end{tabular}
\end{minipage}
\end{center}


\paragraph{Numerical implementation.}
Spatial bilinear upsampling operates in normalized latent space. Gaussian filtering uses reflection padding; residual filtering and fusion use FP32 before conversion to the model dtype.

\paragraph{Backbone sampling and cache refresh.}
Krea uses three latent frames per block and re-noises the corrected clean prediction between stages. LongLive uses eight latent frames per block. We retain its four UniPC~\cite{zhao2023unipc} updates and change the endpoint of the fourth update from zero to the smallest positive noise level in the backbone's schedule. The subsequent clean prediction at $t=0$ brings the total to $N=5$ prediction stages per block. On both backbones, a separate zero-noise forward pass refreshes each branch's normalized, unrotated K/V from the block's final clean latent. We discard the prediction from this pass and keep the final LR sampling prediction as the reference.

\paragraph{Guidance settings.}
Both backbones use a $13\times13$ Gaussian kernel with $\sigma_G=1$ HR latent pixel. Filtering acts independently on each frame and channel. The stage weights are fixed across blocks and backbones; their construction is given below.

\paragraph{Temporal-memory implementation.}
LiteMem follows MemRoPE~\cite{kim2026memrope}, reducing the adopted configuration's three fixed anchors to one. For branch $q\in\{L,H\}$, the initialized history after block $b$ is
\begin{equation}
  \begin{aligned}
    \boldsymbol{\mathcal{H}}_b^q=\big[&\mathbf{A}^q,\mathbf{M}_b^{q,\ell},\mathbf{M}_b^{q,s},\\
                      &\mathbf{R}_{b,1}^q,\mathbf{R}_{b,2}^q,\mathbf{R}_{b,3}^q,\mathbf{R}_{b,4}^q\big].
  \end{aligned}
  \label{eq:litemem_layout}
\end{equation}
Each entry is a latent-frame-level K/V slot: $\mathbf{A}^q$ is the first-frame anchor, $\mathbf{M}_b^{q,\ell}$ and $\mathbf{M}_b^{q,s}$ are long- and short-term summaries, and $\mathbf{R}_{b,1}^q,\ldots,\mathbf{R}_{b,4}^q$ retain the four most recent latent frames. These seven historical slots exclude the next block to be generated and are maintained independently by the two branches.

When K/V entries leave the recent window, we pool them over temporal and spatial dimensions and broadcast the result to a summary slot. Denoting this result by $\overline{\mathbf{E}}_b^q$, we update keys and values separately:
\begin{equation}
  \mathbf{M}_b^{q,u}=(1-\alpha_u)\mathbf{M}_{b-1}^{q,u}+\alpha_u\overline{\mathbf{E}}_b^q,
  \quad u\in\{\ell,s\}.
  \label{eq:litemem_update}
\end{equation}
The new-information weights are $\alpha_\ell=0.01$ and $\alpha_s=0.1$. Summaries are initialized at the first eviction; during warm-up, only available history is used. As in MemRoPE, RoPE~\cite{su2024roformer} is applied when the cached keys are read.

\paragraph{Guidance-weight construction.}
The fixed schedule is motivated by Krea's next-stage re-noising coefficients~\cite{krea_realtime}. With normalized noise level $\sigma_j=t_j/1000$, the clean prediction and fresh noise have coefficients $1-\sigma_j$ and $\sigma_j$. For the first three predictions, we normalize their noise-to-signal ratio by its first-stage value, $\sigma_2/(1-\sigma_2)=15$:
\begin{equation}
  \lambda_k=
  \begin{cases}
    \dfrac{\sigma_{k+1}}{15(1-\sigma_{k+1})}, & k=1,2,3,\\[3pt]
    0, & k=4,5.
  \end{cases}
  \label{eq:supp_guidance_weights}
\end{equation}
Table~\ref{tab:supp_guidance_weights} gives the calculation. The final two weights disable additional reference correction. We use the same weights for every block on both autoregressive backbones.

\begin{table}[!htbp]
\centering
\caption{\textbf{Calculation of the fixed guidance weights.} Noise-to-signal ratios are used only for the first three predictions.}
\label{tab:supp_guidance_weights}
\small
\setlength{\tabcolsep}{4pt}
\renewcommand{\arraystretch}{1.12}
\begin{tabular}{@{}lccccc@{}}
\toprule
Prediction stage $k$ & 1 & 2 & 3 & 4 & 5 \\
\midrule
Next noise $\sigma_{k+1}$ & $15/16$ & $5/6$ & $5/8$ & -- & -- \\
Noise-to-signal ratio & $15$ & $5$ & $5/3$ & -- & -- \\
Guidance weight $\lambda_k$ & $1$ & $1/3$ & $1/9$ & $0$ & $0$ \\
\bottomrule
\end{tabular}
\end{table}

\paragraph{Generation time.}
Table~\ref{tab:supp_generation_time} reports the mean time to generate a 7s video, including LR generation, for the methods in the main comparison. We time each video on two NVIDIA H100 GPUs.

\begin{table}[!htbp]
  \centering
  \caption{\textbf{Generation time on Krea Realtime 14B and LongLive 2.0 5B.} Outputs are $1664\times960$ and $2560\times1408$, respectively. Values are seconds per 7s video; lower is better. Bold: fastest; underline: second fastest within each backbone. $^{*}$FreeSwim is adapted to the corresponding few-step autoregressive backbone.}
  \label{tab:supp_generation_time}
  \small
  \setlength{\tabcolsep}{8pt}
  \renewcommand{\arraystretch}{1.17}
  \begin{tabular}{@{}lrr@{}}
    \toprule
    & \multicolumn{2}{c}{Time (s/video)} \\
    \cmidrule(lr){2-3}
    Method & Krea 14B~\cite{krea_realtime} & LongLive 5B~\cite{longlive2} \\
    \midrule
    LR + interpolation & \textbf{213.50} & \textbf{124.00} \\
    CineScale~\cite{chen2026cinescale} & 749.10 & \underline{1125.30} \\
    FreeSwim$^{*}$~\cite{wu2025freeswim} & 1044.80 & 1137.00 \\
    \textbf{ARLIFT (Ours)} & \underline{694.80} & 1139.10 \\
    \bottomrule
  \end{tabular}
\end{table}

ARLIFT has lower generation time than CineScale and adapted FreeSwim on Krea and similar generation time on LongLive; LR + interpolation remains the fastest.

\section{Evaluation configuration}
\label{sec:supp_evaluation}

\paragraph{VBench implementation.}
VBench~\cite{huang2024vbench} v1 is fixed at commit \href{https://github.com/Vchitect/VBench/tree/fd18b3d055cb0fc6f066ca90fe2c3c8cbb698490}{\texttt{fd18b3d055cb}}, with local checkpoints and a DINO loading compatibility fix. Four dimensions read all segment frames; motion smoothness interpolates between alternating frames. Table~\ref{tab:supp_vbench} specifies spatial preprocessing. Imaging quality uses \texttt{longer} mode with antialiasing disabled.

\begin{table}[!htbp]
\centering
\caption{\textbf{VBench models and spatial preprocessing.} Each metric uses the listed feature extractor and spatial transform before scoring.}
\label{tab:supp_vbench}
\small
\setlength{\tabcolsep}{3pt}
\renewcommand{\arraystretch}{1.16}
\begin{tabular}{@{}p{0.27\linewidth}p{0.69\linewidth}@{}}
\toprule
Metric & Model and input transform \\
\midrule
\raggedright Subject  consistency & \raggedright DINO~\cite{caron2021dino} ViT-B/16; shorter edge 224, preserving aspect ratio. \tabularnewline
\raggedright Background  consistency & \raggedright CLIP~\cite{radford2021clip} ViT-B/32; bicubic resize of shorter edge to 224, then $224\times224$ center crop. \tabularnewline
\raggedright Motion  smoothness & \raggedright AMT-S~\cite{li2023amt}; upstream padding and GPU-memory-dependent interpolation scale. \tabularnewline
\raggedright Aesthetic  quality & \raggedright CLIP~\cite{radford2021clip} ViT-L/14 + LAION linear predictor; same $224\times224$ crop as background consistency. \tabularnewline
\raggedright Imaging  quality & \raggedright MUSIQ~\cite{ke2021musiq} (SPAQ); longer edge 512, preserving aspect ratio, without cropping. \tabularnewline
\bottomrule
\end{tabular}
\end{table}

\paragraph{Segment preparation.}
The scoring segments for Krea and LongLive retain the output resolution and 16\,fps. FFmpeg extracts the intervals in Table~\ref{tab:supp_settings} with lossless H.264 encoding (QP 0), unchanged frame timing, and no spatial transformation. Decoded-frame hashes are verified against the source interval. The ablation reuses the same 24 prompts and generated videos per configuration, changing only the scoring window to cover the transition between the second and third blocks.

\paragraph{Score normalization.}
For imaging quality, VBench divides the mean raw MUSIQ~\cite{ke2021musiq} score by 100. Overall is the arithmetic mean of the five unrounded dimensions. On the $[0,1]$ scale, we round the main-comparison scores to three decimal places and truncate the component ablation scores to the same precision. Tables~2 and~3 of the main paper display percentages in 0.1-point increments, with a trailing zero (e.g., $70.10\%$).

\paragraph{Interpreting temporal consistency scores.}
VBench~\cite{huang2024vbench} assesses subject and background consistency through inter-frame DINO~\cite{caron2021dino} and CLIP~\cite{radford2021clip} feature similarity. The downsampling in Table~\ref{tab:supp_vbench} may not fully reflect fine textures at the original resolution. In the coastal Krea example, both Ours and FreeSwim preserve the foreground rocks and distant coastline as the waves evolve, while Ours shows more distinct foam and sand detail. Sharper textures in Ours and CineScale may introduce larger frame-to-frame feature variations and thus lower similarity-based consistency scores. This is a possible explanation for the difference between visible detail and feature consistency; limitations of such metrics in fine-grained temporal assessment and human alignment have also been reported~\cite{babu2025dynamiceval,han2025videobench}.

\paragraph{Why combine MLLM preferences and VBench?}
We combine preferences from multimodal large language models (MLLMs) with VBench measurements because they answer complementary questions. VBench provides reproducible, dimension-specific measurements~\cite{huang2024vbench}, while prompted MLLMs compare matched outputs under explicit visual criteria. In our VBench setup, DINO uses a 224-pixel short edge, CLIP uses $224\times224$ crops, and MUSIQ uses a 512-pixel long edge (Table~\ref{tab:supp_vbench}). These transformations define the spatial detail available to each metric; inter-frame feature similarity measures consistency within the resulting representation. DINO ViT-B/16 has approximately 85M parameters excluding its projection head~\cite{caron2021dino}, compared with our 5B and 14B generation backbones, but model size alone does not determine evaluator reliability. Our motivation for MLLM evaluation is the ability to make criterion-based comparisons, not an assumption that a larger evaluator is necessarily better.

MLLM evaluation has been studied for generated-video quality~\cite{he2024videoscore,han2025videobench,liu2025uve}, composition~\cite{sun2025t2vcompbench}, and preferences~\cite{wu2024videoprefer,tong2025mjvideo,liu2025videoreward}.

VideoScore learns multi-aspect quality scores from human feedback~\cite{he2024videoscore}; Video-Bench and UVE study prompted MLLMs for quality judgments and report improved human alignment in their evaluations~\cite{han2025videobench,liu2025uve}. VideoGen-Eval supplements content judgments with temporal tools~\cite{yang2025videogeneval}, and VBench-2.0 combines generalist vision-language models with specialized evaluators to assess capabilities beyond appearance~\cite{zheng2025vbench2}. These findings motivate complementary evaluation, without establishing that our particular judges reproduce human preferences. UVE and VMBench also report weaknesses of MLLMs in fine-grained temporal assessment~\cite{liu2025uve,ling2025vmbench}. Our six-frame protocol therefore measures preferences over sampled appearances; it cannot establish the absence of flicker or motion artifacts between samples. We retain VBench temporal measurements and report both forms of evidence.

\section{FreeSwim adaptation}
\label{sec:supp_freeswim}

The FreeSwim adaptation described in the main paper is based on the official implementation~\cite{wu2025freeswim}, fixed at commit \href{https://github.com/WillWu111/FreeSwim/tree/9f35a72f6382696fe2fd02ff02183a249c3090f3}{\texttt{9f35a72f6382}}. Table~\ref{tab:supp_freeswim} provides the complete comparison and backbone-specific settings.

\begin{table}[!htbp]
\centering
\caption{\textbf{FreeSwim implementation differences.} Krea and LongLive denote Krea Realtime 14B and LongLive 2.0 5B, respectively. Window and query sizes are in spatial tokens; stage indices are zero-based.}
\label{tab:supp_freeswim}
\small
\setlength{\tabcolsep}{5pt}
\renewcommand{\arraystretch}{1.13}
\begin{tabular}{@{}p{0.15\linewidth}p{0.29\linewidth}p{0.51\linewidth}@{}}
\toprule
Component & Official implementation & Our backbone-specific implementation \\
\midrule
Initialization & RGB resize followed by VAE encoding. & Retained: bilinear RGB resizing with OpenCV, uint8 conversion, then the backbone's VAE. \\
\midrule
Temporal context & Joint clip processing with bidirectional temporal attention. & Causal blocks of 3 latent frames (Krea) or 8 (LongLive), with 3 past latent frames and separate full/local K/V histories. \\
\midrule
Refinement schedule & Multi-step sampling with a strength-controlled refinement suffix. & Suffix from native stage 3: Krea uses predictions at $t=625,0$; LongLive uses one UniPC step from $t=624$ to $0$. \\
\midrule
Spatial attention & Inward-window attention with shifted spatial queries. & Windows of $31\times53$ (Krea) and $23\times41$ (LongLive), with $4\times8$ query tiles, over the available causal context. \\
\midrule
Attention kernel & FlexAttention implementation. & Explicit masking with scaled dot-product attention for the blockwise, tensor-parallel execution. \\
\midrule
Feature cache & Configurable refresh/reuse interval. & Interval 2: one refresh and one reuse per Krea block; the one-stage LongLive suffix has no cross-step reuse. \\
\bottomrule
\end{tabular}
\end{table}

\section{MLLM-based Preference Evaluation}
\label{sec:supp_llm}

\paragraph{Videos and evaluator configurations.}
We compare Ours, CineScale, and the backbone-adapted FreeSwim on 20 matched video triplets: Krea samples 1--8, 22, and 23, and LongLive samples 8, 9, 11, 13, 16, 18--21, and 24. Each clip is 7s long at 16\,fps; Ours uses the final four-recent-frame LiteMem configuration. The three evaluator configurations are \texttt{GPT~Astra} with Medium and XHigh reasoning, and \texttt{DeepSeek-1017-Flash} (\texttt{deepseek1017flash}) with Low reasoning. This panel checks sensitivity to evaluator family and reasoning effort. Agreement within the panel does not establish agreement with human raters or eliminate biases shared by the models.

\paragraph{Presentation and judging instructions.}
We hide method identities and randomly assign the labels A, B, and C to the candidates. For each candidate, the evaluator uniformly samples six frames and selects the video it prefers overall. The instructions emphasize whether fine details persist, whether image quality and color remain consistent from beginning to end, and the overall visual impression. The same 20 triplets are reused across the five rounds, so the 100 selections per configuration do not represent 100 distinct video comparisons. These sampled-frame judgments describe model preferences; they are not calibrated against human ratings in this study.

\FloatBarrier
\begin{samepage}
\paragraph{Aggregation and results.}
We aggregate five runs per evaluator configuration over the same 20 comparisons, yielding 100 selections: 50 for each backbone. A method's preference rate is its share of these selections. Ours leads under all three configurations when the two backbones are pooled, with the larger advantage on LongLive. Table~\ref{tab:supp_llm} gives the separate backbone results.

\begin{center}
\begin{minipage}{\linewidth}
\centering
\captionof{table}{\textbf{MLLM preference rates by backbone.} Higher is better; 50 automated selections per setting and backbone. $^{*}$FreeSwim is backbone-adapted.}
\label{tab:supp_llm}
\small
\setlength{\tabcolsep}{3pt}
\renewcommand{\arraystretch}{1.12}
\begin{tabular*}{\linewidth}{@{\extracolsep{\fill}}lccc@{}}
\toprule
Evaluator & ARLIFT (Ours) & CineScale & FreeSwim$^{*}$ \\
\midrule
\multicolumn{4}{@{}l@{}}{\textbf{Krea Realtime 14B}} \\
\texttt{GPT~Astra} (Medium) & 52\% & 48\% & 0\% \\
\texttt{GPT~Astra} (XHigh) & 46\% & 50\% & 4\% \\
\texttt{DeepSeek-1017-Flash} (Low) & 38\% & 50\% & 12\% \\
\midrule
\multicolumn{4}{@{}l@{}}{\textbf{LongLive 2.0 5B}} \\
\texttt{GPT~Astra} (Medium) & 100\% & 0\% & 0\% \\
\texttt{GPT~Astra} (XHigh) & 100\% & 0\% & 0\% \\
\texttt{DeepSeek-1017-Flash} (Low) & 60\% & 22\% & 18\% \\
\bottomrule
\end{tabular*}
\end{minipage}
\end{center}
\end{samepage}

\section{Agent-guided memory updates}
\label{sec:supp_agent_memory}

\subsection{Experimental setup and memory updates}
The exploratory comparison of agent-guided memory updates uses LongLive 2.0 5B and the same 24 prompts, seed 610009, $2560\times1408$ HR resolution, and 16\,fps output as the main LongLive experiment. Both configurations use the five VBench metrics and the 1.5--4.0s scoring window, corresponding to RGB frame indices $24\leq i<64$. Scores are reported as percentages to one decimal place, and Overall is the equally weighted mean of the five metrics. The frozen backbone, sampling procedure, and spatial guidance follow Appendix~\ref{sec:supp_implementation}.

This variant replaces the summary-update rule in both the LR and HR branches. Each branch retains one first-frame anchor, one long-term summary, one short-term summary, and four recent latent-frame K/V slots, alongside the eight-frame current block. The branches maintain separate histories, and the complete LR sequence is generated before HR synthesis. In each branch, the first block initializes both summaries by pooling all three evicted latent frames. Agent routing starts after the second block and supplies context for the third and subsequent blocks. The final block requires no further routing call.

At each routing boundary, the agent partitions all legal evicted latent IDs into three disjoint groups: \texttt{long\_only}, \texttt{short\_only}, and \texttt{both}. For $n$ candidates, the first two groups each contain $\lfloor n/3\rfloor$ IDs, and the third contains the remainder. Thus, a regular eight-candidate update assigns two frames to each exclusive group and four to both summaries. No candidate is discarded. The long-term summary pools \texttt{long\_only} and \texttt{both}; the short-term summary pools \texttt{short\_only} and \texttt{both}. Keys and values are pooled separately over temporal and spatial positions after the completed block's clean-K/V refresh, before applying temporal RoPE. The EMA weights on new information are $\alpha_\ell=0.2$ and $\alpha_s=0.5$, compared with $0.01$ and $0.1$ in LiteMem. This comparison therefore evaluates the combined routing and faster-update variant.

\subsection{Agent inputs and task instructions}
The agent uses \texttt{deepseek-flash} with Low reasoning effort. Each request includes the original generation prompt, branch and block indices, legal candidate IDs, the four most recent completed IDs, required group sizes, and previous memory-update records. RGB previews show the candidates and recent completed frames; the recent frames provide context and are not eligible for reassignment. Previous records contain pooled latent IDs and their group assignments, rather than images of the current EMA summaries. For HR routing, the request additionally includes the next block of the already completed LR reference. LR routing has no future-frame input.

Previews use the native causal VAE with independent decoder states for each branch. For every latent frame, the last corresponding RGB frame is resized to fit $192\times106$ pixels and labeled with its latent ID and timestamp. Contact sheets contain at most 12 previews in four columns, encoded as JPEG at quality 87. These previews are used only for routing. Final video export resets the decoder cache and decodes the complete generated latent sequence from its beginning, independently of the preview stream.

The agent must return exactly one JSON object with the three group keys and integer ID arrays. The implementation checks the group sizes, ID validity, uniqueness, and complete coverage before updating either summary. The following task instruction is used verbatim:

\begin{quote}
\small
Partition every legal evicted latent ID of the current branch exactly once into \texttt{long\_only}, \texttt{short\_only}, or both.

Judge each candidate by the useful information it contributes relative to the supplied temporal context, rather than by visual attractiveness or difference alone.

For \texttt{long\_only}, prioritize clear evidence of persistent subject identity, appearance, object properties, and scene structure. Newly revealed content may also be useful when neighboring observations support its persistence. Stable information need not remain at the same image coordinates.

For \texttt{short\_only}, prioritize evidence of current pose, action progression, motion direction, temporary interactions, and recent state changes useful for continuing the next block. Do not treat this group as a destination for corrupted frames merely because they look different.

Use both when a frame provides useful evidence for both persistent properties and recent states. Do not use both as a default for uncertain cases; respect its required group size.

Compare candidates across time. Distinguish ordinary subject motion, camera movement, occlusion, lighting changes, and newly visible content from obvious generation artifacts. A large visual difference does not necessarily indicate useful new information. Consider whether each candidate reinforces established information, adds persistent new content, or primarily describes a temporary change.

Use the previous memory-update records as partial historical context. These records list the earlier latent IDs and their group assignments when applicable. The listed IDs identify the frames pooled into each summary; they do not visualize the current EMA summaries. Use the next-block LR reference when provided. Do not assume access to unavailable future frames.

Use only the legal evicted IDs of the current branch. Match every required group size exactly. The three groups must be mutually exclusive and together cover all legal candidates. Do not add a discard category.

Return one JSON object with exactly the keys \texttt{long\_only}, \texttt{short\_only} and both, each containing an array of integer latent IDs. Return no prose or Markdown.
\end{quote}

\FloatBarrier
\section{Additional visual comparisons}
\label{sec:supp_minimax_ic}
From 36 new prompts, we select six examples each for Krea (Figs.~\ref{fig:supp_krea_1}--\ref{fig:supp_krea_2}) and LongLive (Figs.~\ref{fig:supp_longlive_1}--\ref{fig:supp_longlive_2}). CineScale~\cite{chen2026cinescale}, adapted FreeSwim$^{*}$~\cite{wu2025freeswim}, and ARLIFT share each prompt and seed. Columns show full frames 0, 37, 74, and 111 (zero-based) at 16\,fps.

\subsection{Krea Realtime 14B}
\label{sec:supp_krea_gallery}
\noindent\begin{minipage}{\linewidth}
\centering
\includegraphics[width=0.855\linewidth]{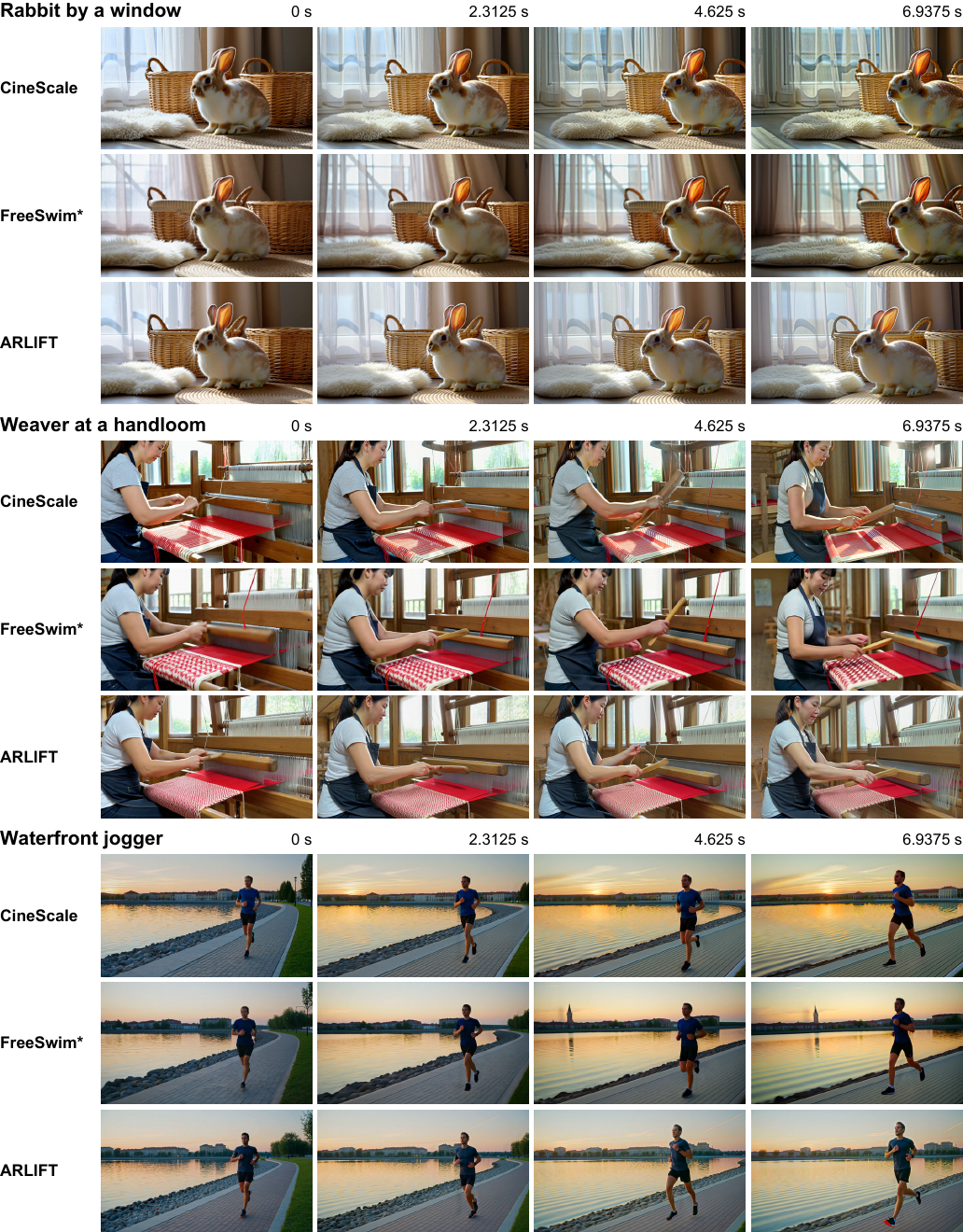}
\captionof{figure}{\textbf{Krea Realtime 14B} ($1664\times960$). A rabbit by a window, a weaver at a wooden loom, and a runner on a waterfront path.}
\label{fig:supp_krea_1}
\end{minipage}\par

\clearpage

\noindent\begin{minipage}{\linewidth}
\centering
\includegraphics[width=0.855\linewidth]{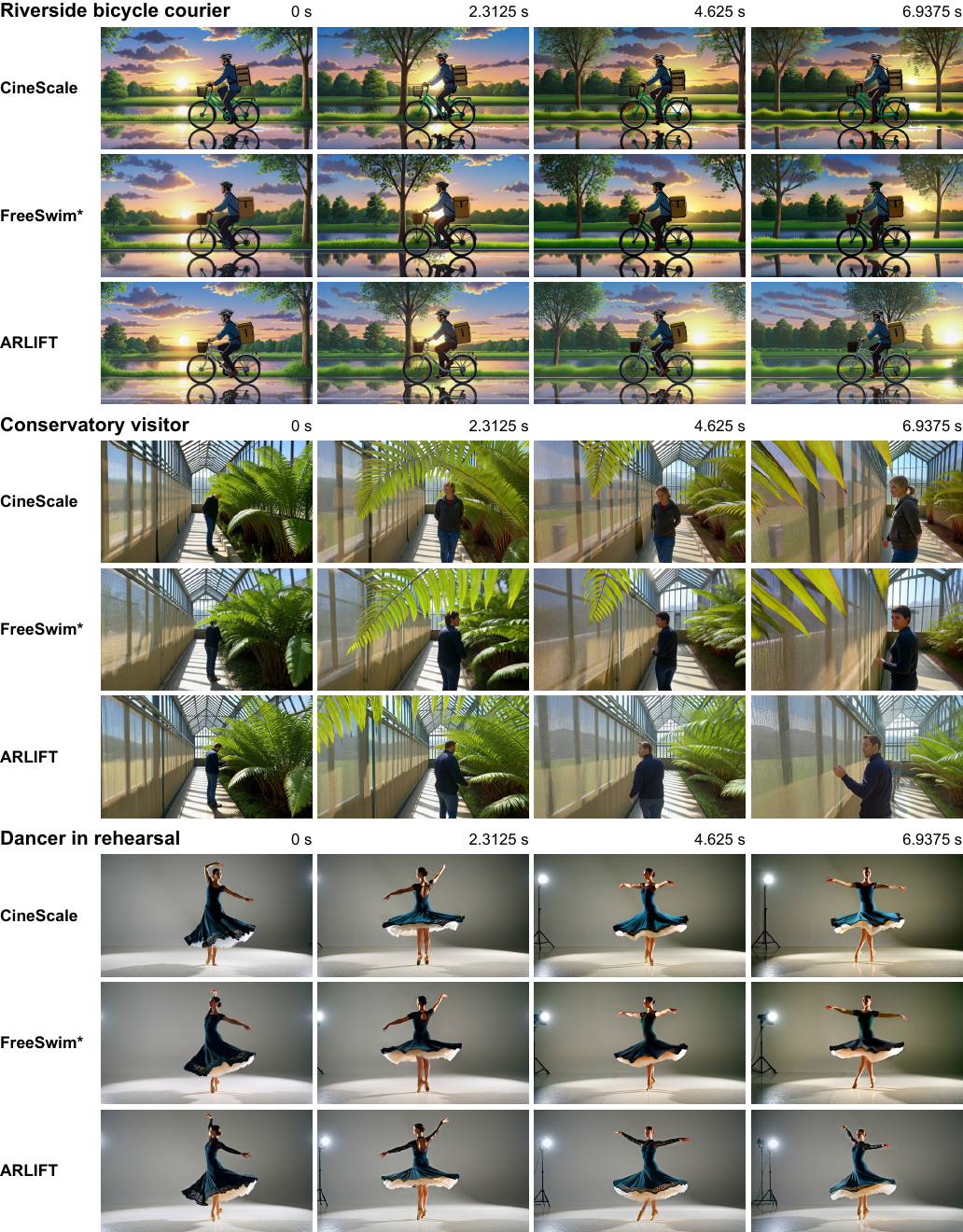}
\captionof{figure}{\textbf{Krea Realtime 14B.} An animated bicycle courier, a visitor beside a fern in a conservatory, and a dancer turning in a studio.}
\label{fig:supp_krea_2}
\end{minipage}\par

\clearpage

\subsection{LongLive 2.0 5B}
\label{sec:supp_longlive_gallery}
\noindent\begin{minipage}{\linewidth}
\centering
\includegraphics[width=0.855\linewidth]{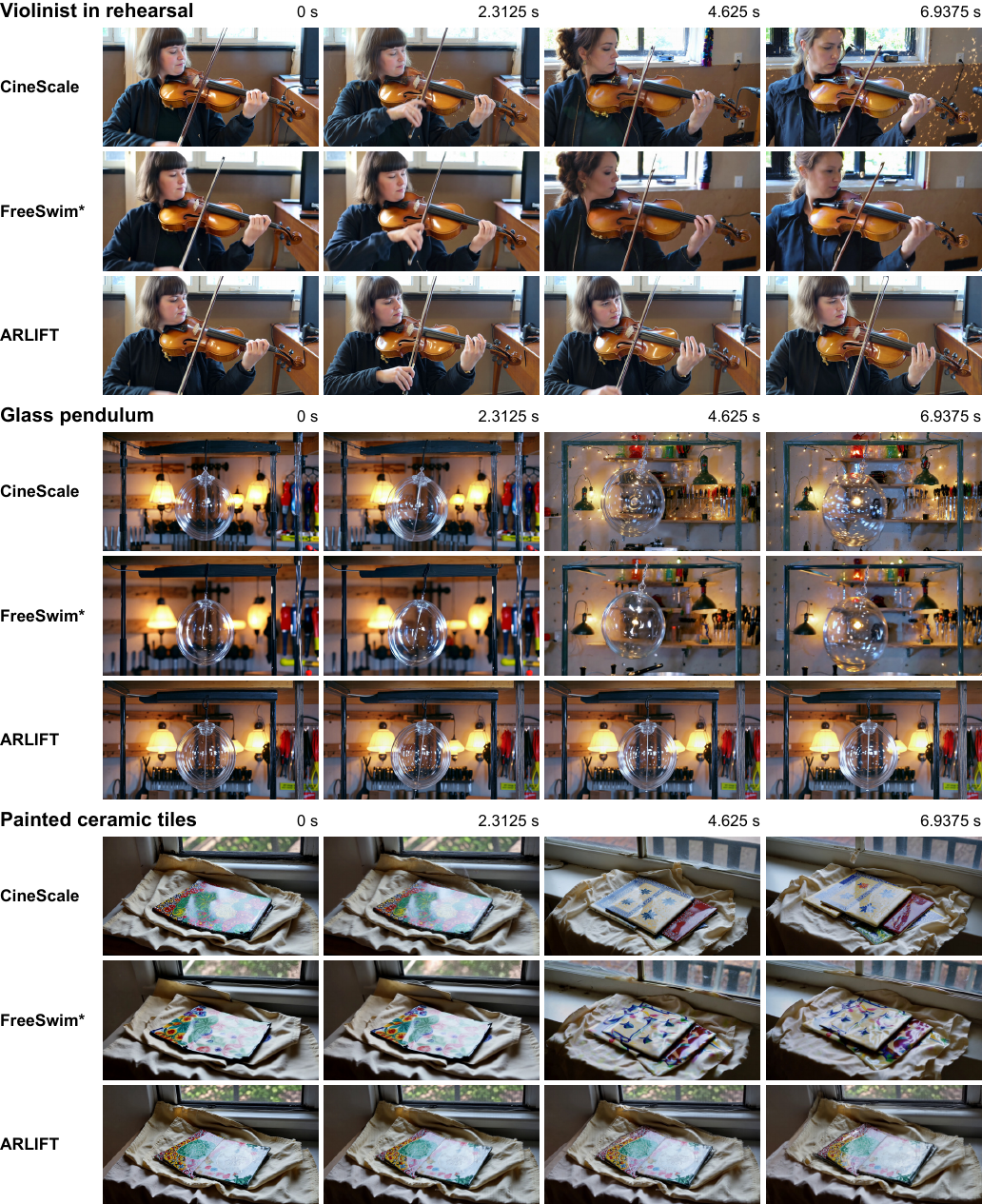}
\captionof{figure}{\textbf{LongLive 2.0 5B} ($2560\times1408$). Matched frames show a violinist in rehearsal, a glass pendulum, and patterned ceramic tiles.}
\label{fig:supp_longlive_1}
\end{minipage}\par

\clearpage

\noindent\begin{minipage}{\linewidth}
\centering
\includegraphics[width=0.855\linewidth]{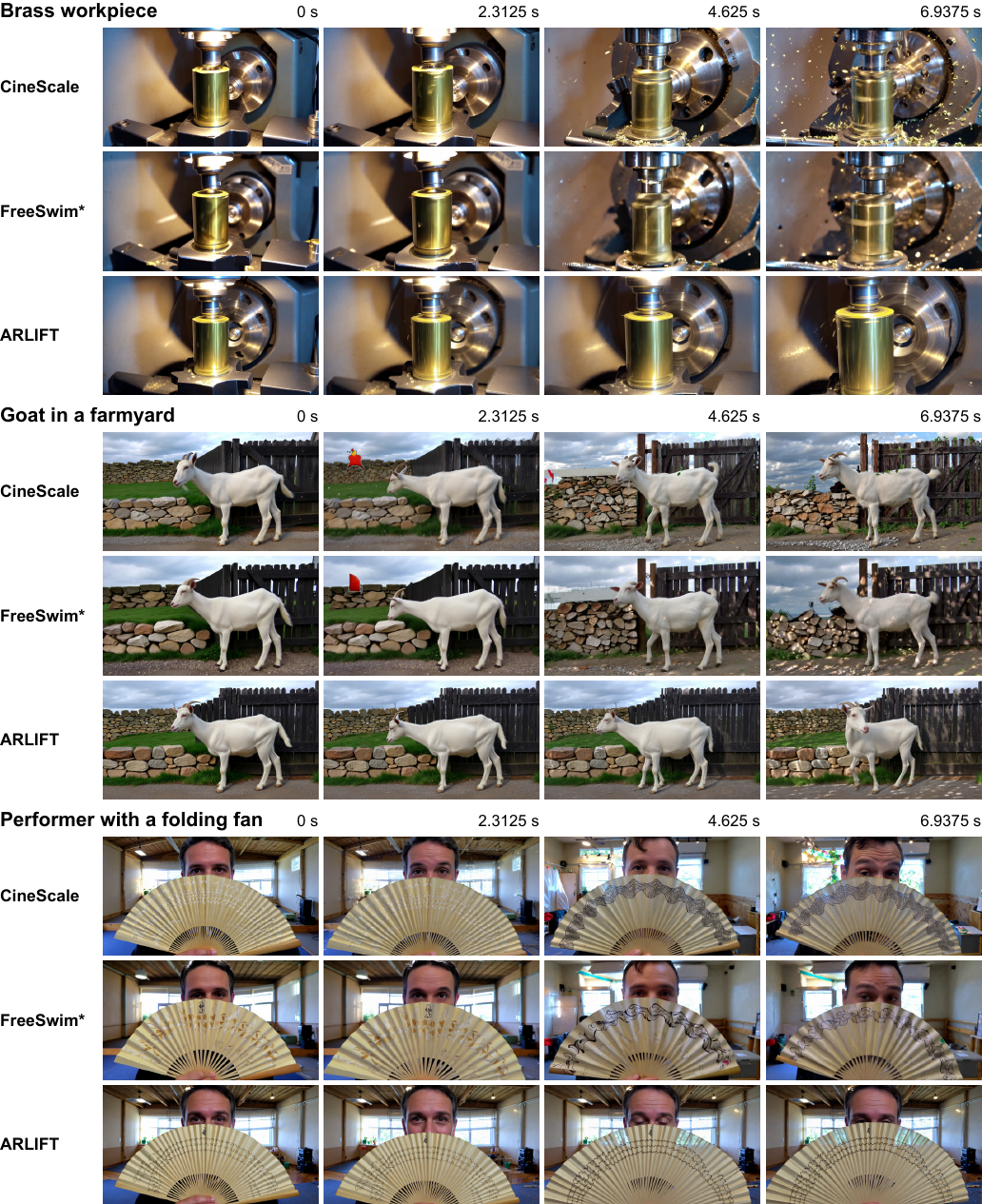}
\captionof{figure}{\textbf{LongLive 2.0 5B.} Reflections on a brass workpiece, a goat turning its head, and a performer holding a folding fan.}
\label{fig:supp_longlive_2}
\end{minipage}\par

\clearpage

\subsection{MiniMax-H3}
\label{sec:supp_minimax_gallery}
Figures~\ref{fig:supp_minimax_1}--\ref{fig:supp_minimax_3} show all 12 MiniMax-H3~\cite{minimax_h3} pairs. NVIDIA IC~\cite{gao2026openh3regenerate2k} and ARLIFT upscale the same Pika-H3-Flex~\cite{pika_h3_flex} drafts from $1344\times768$ to $2688\times1536$ with the same prompts, native reference conditioning, and eight HyperFlow steps at HR (HF8). LMS Sharp is disabled for both methods. Only NVIDIA IC applies the task-specific LoRA for refinement. ARLIFT uses Gaussian-filtered guidance with native bidirectional attention and no LiteMem. We score each complete 124-frame video at 24\,fps. The columns show four uniformly spaced full frames (0, 41, 82, and 123, zero-based).

\noindent\begin{minipage}{\linewidth}
\centering
\includegraphics[width=0.93\linewidth]{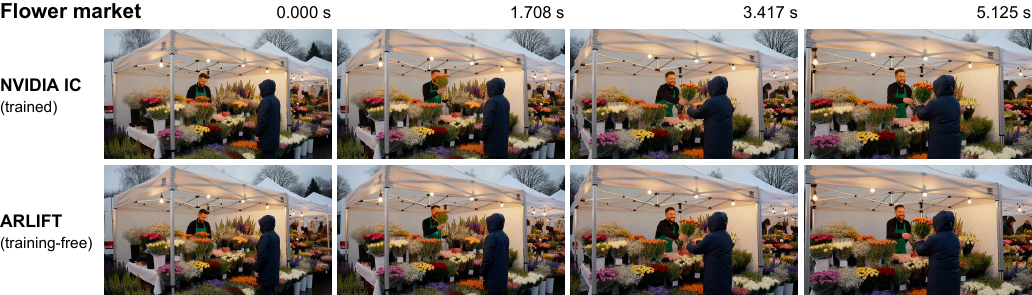}
\par\kern2pt
\includegraphics[width=0.93\linewidth]{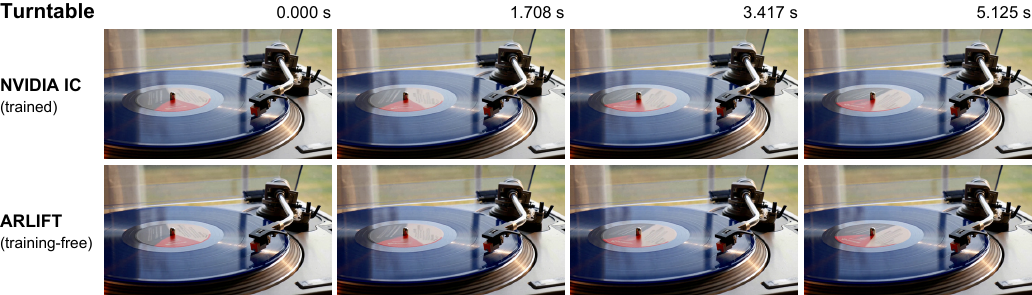}
\par\kern2pt
\includegraphics[width=0.93\linewidth]{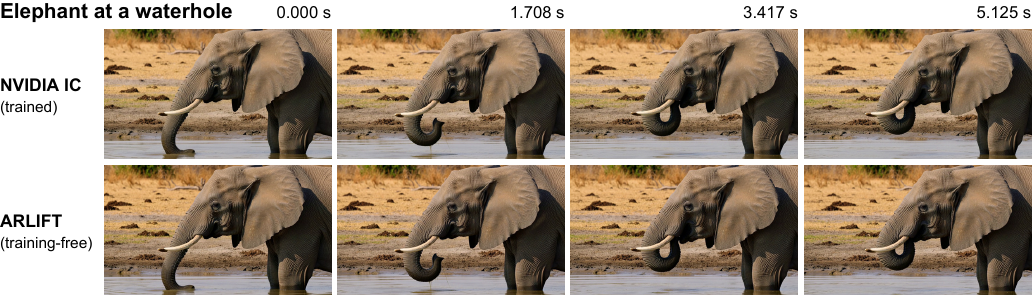}
\par\kern2pt
\includegraphics[width=0.93\linewidth]{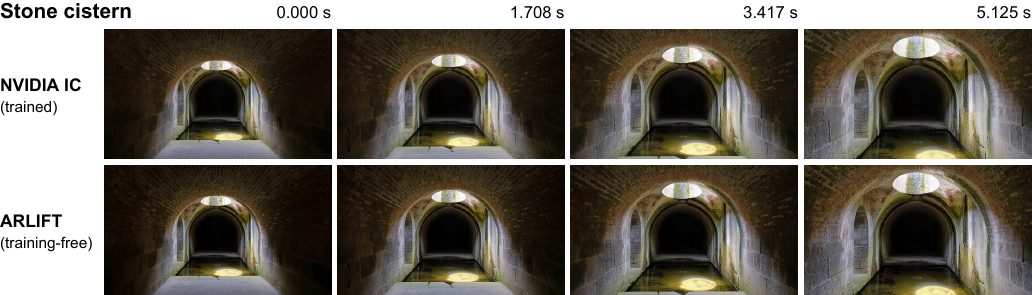}
\captionof{figure}{\textbf{Matched frames} show floral detail, turntable reflections, the elephant's trunk, and repeated stone arches.}
\label{fig:supp_minimax_1}
\end{minipage}\par

\clearpage

\noindent\begin{minipage}{\linewidth}
\centering
\includegraphics[width=0.93\linewidth]{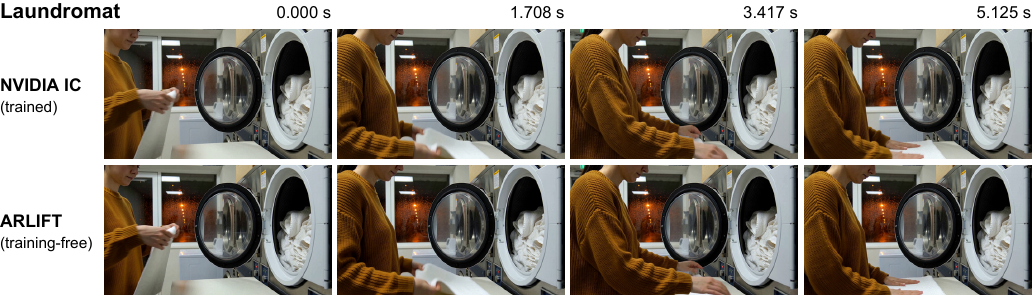}
\par\kern2pt
\includegraphics[width=0.93\linewidth]{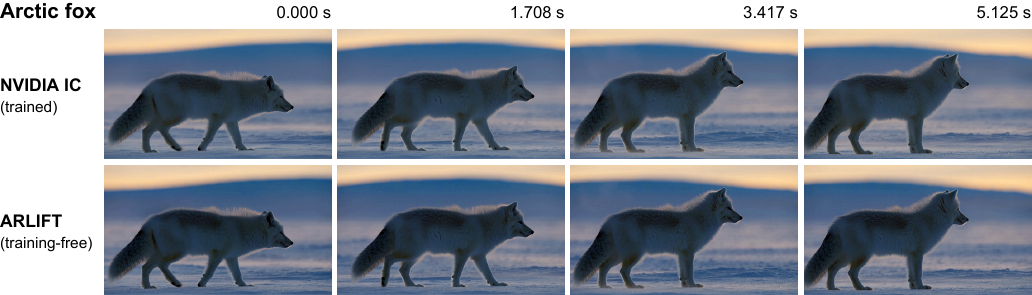}
\par\kern2pt
\includegraphics[width=0.93\linewidth]{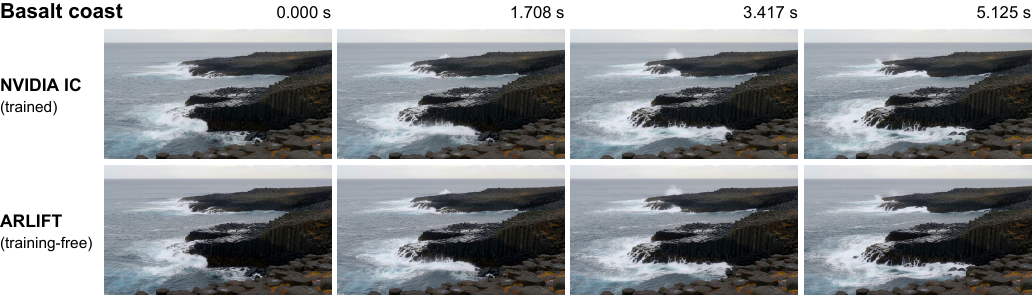}
\par\kern2pt
\includegraphics[width=0.93\linewidth]{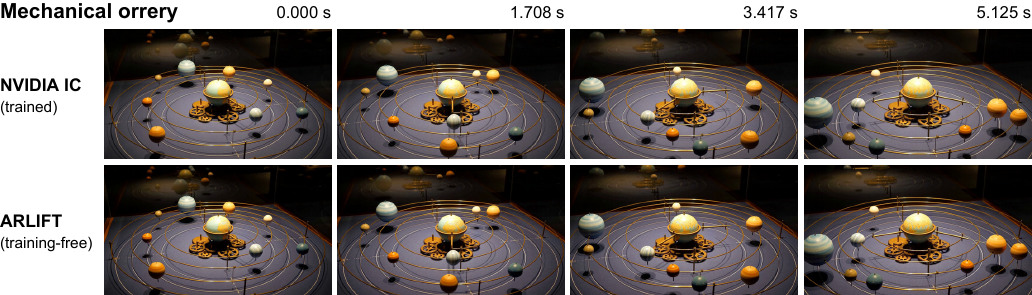}
\captionof{figure}{\textbf{Matched frames} show fabric and metal surfaces, fur against snow, coastal foam, and the orrery's moving arms.}
\label{fig:supp_minimax_2}
\end{minipage}\par

\clearpage

\noindent\begin{minipage}{\linewidth}
\centering
\includegraphics[width=0.93\linewidth]{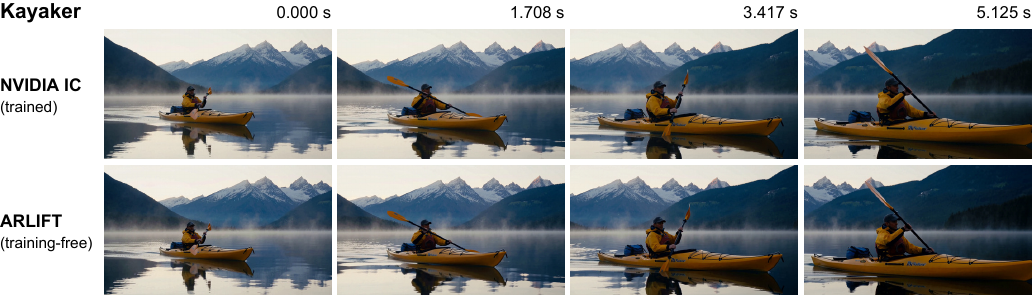}
\par\kern2pt
\includegraphics[width=0.93\linewidth]{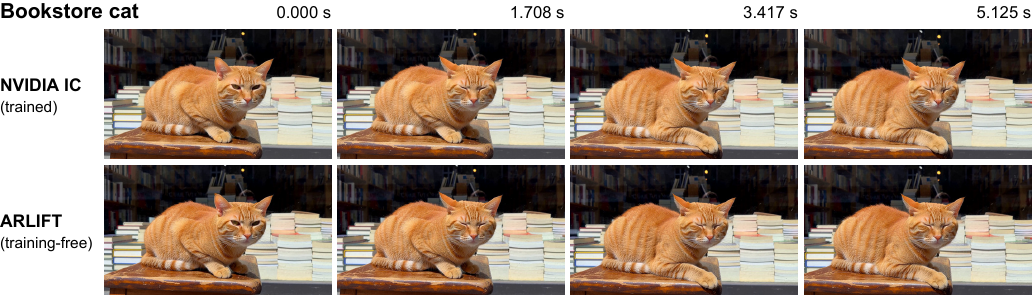}
\par\kern2pt
\includegraphics[width=0.93\linewidth]{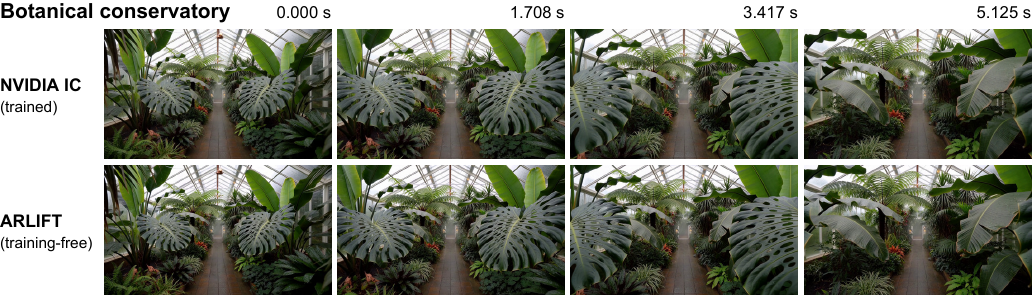}
\par\kern2pt
\includegraphics[width=0.93\linewidth]{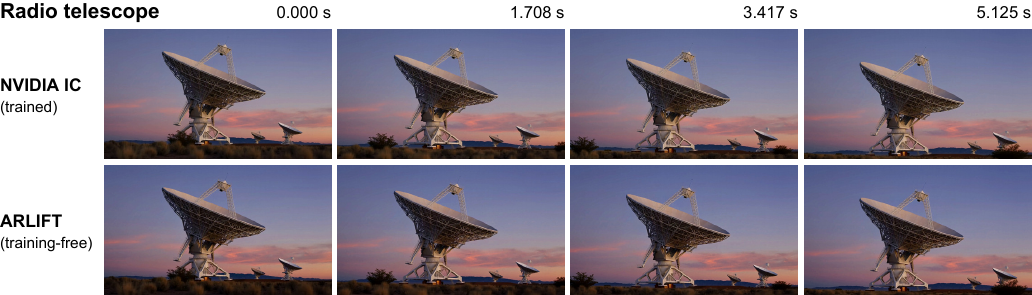}
\captionof{figure}{\textbf{Matched frames} show paddle motion, fur against book edges, overlapping foliage, and the telescope's latticework.}
\label{fig:supp_minimax_3}
\end{minipage}\par

\end{document}